\RequirePackage{fix-cm}
\documentclass[11pt,letterpaper]{article}
\usepackage{microtype}
\usepackage[utf8]{inputenc}
\usepackage[american]{babel}
\usepackage{mathtools}
\usepackage{amssymb}
\usepackage{booktabs}
\usepackage{amsthm}
\usepackage{enumitem}
\usepackage{graphicx}
\usepackage{capt-of}
\usepackage{adjustbox}
\usepackage{multirow}
\usepackage{tabularx}
\usepackage[table]{xcolor}
\usepackage{pifont}
\usepackage{placeins}
\usepackage{preprint}
\lstdefinestyle{paper-pseudocode}{
  style=cubeai-pseudocode,
  emph={lift,dwt,detail_energy,quantile,sigmoid,binary_entropy,extend,flatten,idwt,mix,project,mean}
}
\definecolor{tblDirect}{HTML}{F7FAFA}
\definecolor{tblCompute}{HTML}{F7FAFA}
\definecolor{tblDelib}{HTML}{F7FAFA}
\definecolor{tblPivot}{HTML}{EAF2F1}
\definecolor{tblTranslate}{HTML}{F7FAFA}
\definecolor{tblCompress}{HTML}{F7FAFA}
\definecolor{tblOurs}{HTML}{EAF2F1}

\newcommand{\headcell}[1]{\textbf{#1}}
\newcommand{\resulttableformat}{%
  \footnotesize
  \setlength{\tabcolsep}{4pt}%
  \renewcommand{\arraystretch}{1.12}%
  \let\rowpivot\relax
}

\newcommand{\rowpivot}{\rowcolor{tblOurs}}

\newcolumntype{L}[1]{>{\raggedright\arraybackslash}p{#1}}
\newcolumntype{C}[1]{>{\centering\arraybackslash}p{#1}}
\newcolumntype{Y}{>{\raggedright\arraybackslash}X}
\newcolumntype{Z}{>{\centering\arraybackslash}X}
\renewcommand{\arraystretch}{1.08}
\theoremstyle{plain}
\newtheorem{proposition}{Proposition}

\theoremstyle{remark}

\title{Which Fields Need a Solve?\protect\CubeTitleBreak
  Auditing Confidence Scores for Neural Operators}
\author{%
  \CubeAuthor{Cheng Chen}{1,*,\CubeCorresponding}\quad
  \CubeAuthor{Yi Xu}{1,2,*}\quad
  \CubeAuthor{Wenzhuo Lei}{1}\quad
  \CubeAuthor{Mufan Cao}{1}\quad
  \CubeAuthor{Weidong Wu}{1}\quad
  \CubeAuthor{Zhiyuan Cao}{3}%
}
\CubeAffiliations{%
  \CubeAffiliation{1}{TJU}\qquad
  \CubeAffiliation{2}{ZJU}\qquad
  \CubeAffiliation{3}{UIUC}%
}
\CubeContact{%
  \textsuperscript{*}Equal contribution.\qquad
  \textsuperscript{\CubeCorresponding}Corresponding author: Cheng Chen (\CubeEmail{chenceason10@gmail.com}).%
}
\hypersetup{
  pdftitle={Which Fields Need a Solve? Auditing Confidence Scores for Neural Operators},
  pdfauthor={Cheng Chen, Yi Xu, Wenzhuo Lei, Mufan Cao, Weidong Wu, Zhiyuan Cao},
  pdfsubject={Preprint},
  pdfkeywords={Neural operators, physical verification, selective prediction, error ranking}
}

\begin{document}
\maketitle
\begin{abstract}
Which neural operator predictions should a solver check? We compare verification policies on fixed predictions. We select two policies for similar pressure risk and different discharge errors. On 20,000 new Darcy fields they exchange $45.6\%$ of their solver slots and leave mean discharge errors of $2.62\%$ and $2.77\%$. At a $20\%$ quota, equation defects recover the most field error on average in all four tasks, yet lead on only one of four physical observables. On $64^3$ phase fields, propagating a dense covariance through free energy raises the share of free-energy loss recovered from $13.17\%$ to $25.55\%$ at the same 100 checks. Partial solves introduce a second reversal. In a dielectric scattering replay at a mean cost of 2 ms per arrival, residual screening recovers $1.37\%$ of field loss, below random selection at $4.32\%$. A policy trained to predict recoverable error reaches $9.36\%$. We provide case-level scores and replay code to evaluate these choices at fixed quotas, mean costs and deadlines.

\end{abstract}

{\begin{minipage}{\textwidth}
\centering
\includegraphics[width=\textwidth]{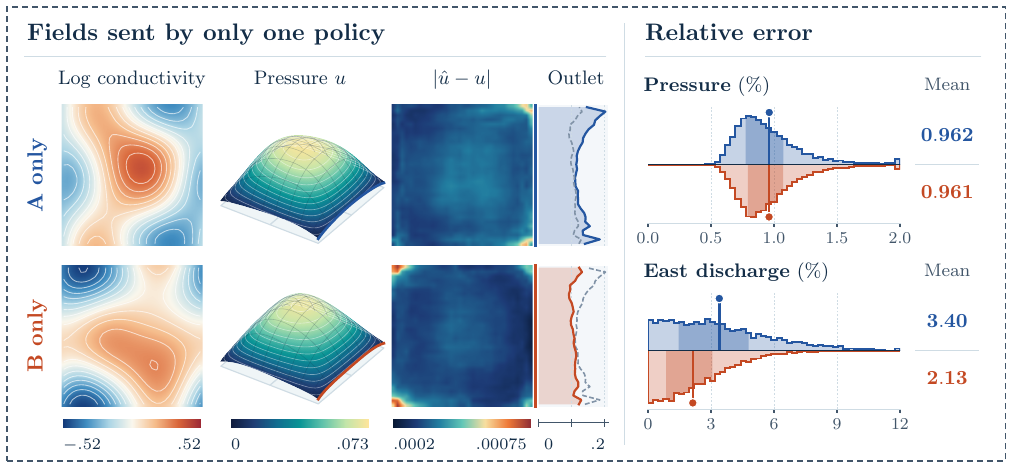}
\captionsetup{hypcap=false}
\captionof{figure}{\textbf{The exchanged fields have similar pressure errors but different discharge errors.}
Each row averages 5,477 model--field pairs. Outlet profiles show absolute contributions to relative discharge error (\%) along the eastern edge. Dashed traces give the other group. In the mirrored histograms, darker shading spans the middle half, dots mark means and the final bin includes overflow.}
\label{fig:icml_teaser}
\end{minipage}}
\vspace{.9em}

\section{Introduction}
\label{sec:intro}

A groundwater model predicts pressure across an aquifer. A solver can check one prediction in five. Water managers care about discharge at the eastern outlet. Which fifth should the solver check?

Pressure error weights every grid cell equally. Discharge depends on a single column, where conductivity amplifies some errors and contributions of opposite sign can cancel. Figure~\ref{fig:icml_teaser} shows what this means for verification. We select two policies on calibration data to match pressure risk while separating discharge loss, then freeze them for a test on 20,000 new fields. Among the fields checked exclusively by one policy, pressure errors average $0.962\%$ and $0.961\%$. Discharge errors average $3.40\%$ and $2.13\%$. Only these exchanged fields can change the outcome.

A second difficulty arises when the solver cannot finish every correction. A large residual can identify a case that takes a long time to repair. In scattering, a policy that prioritizes these cases can spend more time per correction and remove less error than random requests.

We study both effects with a paired benchmark. We first isolate how the choice of score changes the verification queue. We then compare eight scores on four tasks, keeping the predictions fixed while changing the loss. Finally, we replace exact checks with timed corrections and measure the error removed before the budget runs out. These comparisons give a practical test for when to change the score, when to change the correction, and when to solve the entire batch.

\section{Related Work}
\label{sec:related}

\paragraph{Scientific benchmarks and operator failure.}
Neural operators learn maps between functions~\citep{kovachki2023neural}. Fourier layers mix spectral modes~\citep{li2020fourier}, wavelet layers resolve local scales~\citep{gupta2021multiwavelet,tripura2023wavelet}, and DeepONet separates the input representation from the output coordinates~\citep{lu2021learning}. PDEBench reports field, boundary and frequency errors~\citep{takamoto2022pdebench}. The Well extends evaluation across physical scales and forecast dynamics~\citep{ohana2024well}. Failures also depend on the architecture and equation~\citep{shikhman2026diagnosing}. We add a decision to each forecast. Given the same fields, how much of a chosen loss can a verifier remove?

\paragraph{Uncertainty quantification for neural operators.}
Deep ensembles and MC dropout use variation across predictions~\citep{lakshminarayanan2017simple,gal2016dropout}. Single-pass alternatives estimate uncertainty from distances in feature space~\citep{van2020uncertainty,liu2020simple}. Their relative performance can change under distribution shift~\citep{ovadia2019can}. For PDEs, ensembles can expose localized failures under shift~\citep{mouli2024uqood}. Randomized priors and probabilistic operators model uncertainty over fields~\citep{garg2023randomized,bulte2025probabilistic}. LUNO propagates parameter uncertainty through a linearized operator~\citep{magnani2025luno}. We hold the forecast fixed when comparing these rankings with physical defects and inexpensive observables. We separately measure the effect of changing the predictor.

\paragraph{Selective prediction and deferral.}
Selective prediction trades coverage against accepted risk~\citep{elyaniv2010selective,geifman2017selective}. AUGRC measures undetected failures and AURC integrates conditional risk~\citep{traub2024flaws,zhou2025aurc}. Deferral accounts for downstream errors~\citep{mozannar2020defer}. Conformal methods target predictive coverage under exchangeability~\citep{lei2018distribution,angelopoulos2023conformal,garg2025distributionfree} or long-run coverage under drift~\citep{gibbs2021adaptive}. With exact checks and a fixed loss, our gain reduces to a function of selective risk and coverage. Partial repairs require the loss after each action and the time it consumes.

\paragraph{Representation dependence of confidence.}
Energy scores, probes and gradient norms use different signals for failure detection~\citep{liu2020energy,kushibar2022layer,pavlitska2025extracting,huang2021gradnorm}. A reparameterization can change an approximate posterior while preserving the predictor~\citep{roy2024reparameterization}. We test whether this changes solver assignments. A full covariance transformed with the features preserves Mahalanobis distance~\citep{lee2018mahalanobis}. A related trace identity gives an invariant variance control for our Darcy models.

\paragraph{Numerical correction and solver work.}
Residual-based correction solves a local variational problem around a learned prediction~\citep{cao2023residual}. HINTS combines learned updates with conventional relaxation inside the solver~\citep{zhang2024blending}. ANCHOR monitors a residual statistic to trigger numerical corrections during long rollouts~\citep{roy2025anchor}. Here the verifier allocates shared work across independent cases. We measure the benefit of partial corrections and compare screening with solving every case.

\paragraph{The unit of comparison.}
Across these areas, changing the predictor, the score, and the downstream solver together can make an improvement hard to attribute. For example, a more accurate predictor can lower accepted-case error even when its score yields the same ordering. A more expensive solver can recover more error even when its queue has no better information about difficult inputs. The paired design fixes the trained predictor and solver actions, compares distinct scores on exactly the same held-out cases, and reports the size and consequences of the resulting queue exchange.

\section{Evaluation Protocol}
\label{sec:core}
\label{sec:protocol}
\label{sec:method}
\label{sec:theory}
\label{sec:complexity}

\begin{figure}[!htbp]
\centering
\includegraphics[width=.94\linewidth]{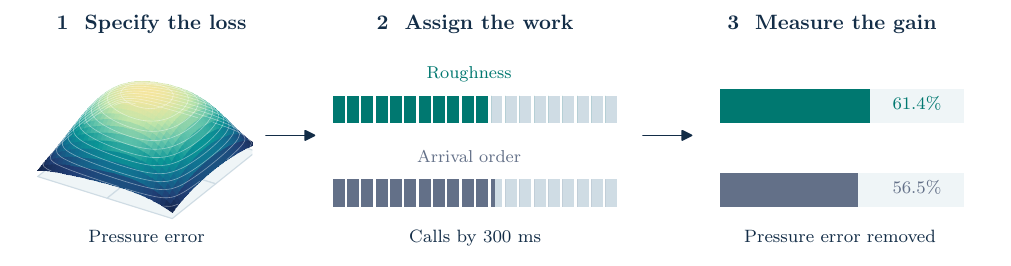}
\caption{\textbf{A verification decision under a deadline.} Each strip represents 100 Darcy cases in groups of five. At 300 ms, input roughness completes fewer solves than arrival order but removes more pressure loss ($61.4\%$ versus $56.5\%$). The surface shows a mean reference field.}
\label{fig:workflow}
\end{figure}

\paragraph{1. Specify the loss.}
Freeze a predictor and its outputs $\hat u_i$ on $n$ cases with references $u_i$. Let $\ell_i$ be relative field error $\|\hat u_i-u_i\|_2/\|u_i\|_2$ or absolute relative error in a specified nonzero observable $Q(u_i)$. Select checkpoints on validation data and fit score directions and thresholds on calibration data. Within a comparison, policies share the test cases and predictions. Supervised scores use the same calibration subsets.

\paragraph{2. Assign the work.}
With a fixed quota, send the highest-scoring fifth to the solver and accept the rest. Coverage $c$ is the fraction accepted. A severe miss is an accepted case above the calibration 90th percentile of error. We divide misses by all severe test cases. For a deadline, charge inference, scoring, setup and correction and credit only completed work. In a stream, decisions can use only information available at arrival.

\paragraph{3. Measure the gain.}
Let $\ell_i'$ be the loss of the field returned to the user. The fraction of the original loss removed is
\begin{equation}
 G_\ell=\frac{\sum_i(\ell_i-\ell_i')}{\sum_i\ell_i}.
 \label{eq:gain}
\end{equation}
An unsuccessful correction can have negative gain. For exact replacement, $G_\ell=1-cR$, where $R$ is mean accepted loss divided by the overall mean. Random selection gives expected gain $1-c$. This identity lets us compare with selective prediction and pinpoints where a fixed ranking ceases to suffice.

\paragraph{What varies across tests?}
Figure~\ref{fig:workflow} illustrates the protocol. We vary the scoring coordinates on frozen predictors (Section~\ref{sec:representation}), the loss at fixed selections (Section~\ref{sec:screening}) and the available solver work (Section~\ref{sec:verification_value}). Paired intervals resample whole test cases jointly across fixed models, recomputing the cutoff. We report variation across fits separately. The supplement includes the scores, losses and scripts for these comparisons.

\section{When Do Queue Changes Matter?}
\label{sec:analysis}
\label{sec:representation}

\paragraph{An intervention that preserves the forecast.}
Rotate a hidden representation by an orthogonal matrix $U$ and apply $U^\top$ before decoding. The field is unchanged. To score it, measure how close the rotated component magnitudes are to a within-case quantile. Specifically, average binary entropy over sigmoid-transformed signed deviations from this threshold. A rotation can reverse the score order while leaving predictions fixed (Appendix~\ref{app:shear}). Calibration chooses the direction of the score. The two queues disagree on a case when exactly one policy requests a check.

\paragraph{Similar retained error can hide a queue change.}
At 80\% coverage, rotating adjacent wavelet coefficients on electromagnetic (EM) fields changes $21.4\%$ of decisions (Figure~\ref{fig:audit_comparison}). Each exchange changes two decisions, so $107$ of $200$ solver slots turn over on average. The retained ratio moves by $+0.10$ percentage points (pp), with paired 95\% interval $[-0.04,0.26]$. The severe-miss gap is $+4.98$ pp $[-3.43,12.20]$. The data establish a change of queue but leave open whether it harms tail protection. Both scores were oriented on calibration. Forcing the original direction after rotation raises disagreement to $38.08\%$.

\CubeInlineEvidence{%
\textbf{How much does accuracy matter?}\enspace On $32^2$ Darcy flow, a $15^\circ$ channel rotation changes $3.13\%$ of Darcy decisions at $0.91\%$ mean field error. At full dielectric contrast, varying the source in each fixed medium gives $1.26\%$ error and $20.73\%$ disagreement at $45^\circ$. Here a rank-16 model represents the response of each fixed medium. Its low error coexists with nearly as much turnover as in the EM test.

\textbf{Which cases move?}\enspace On weakly scattering fields a fixed $45^\circ$ rotation changes $5.21\%$ of decisions. Most scores retain their relative order. Even a small displacement can move a case across the cutoff if it starts close to the last available solver slot.
}{%
\includegraphics[width=\linewidth]{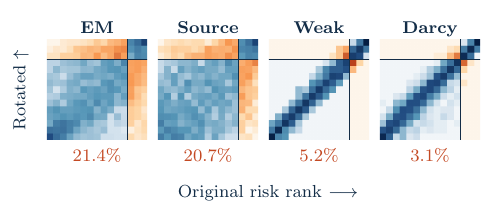}
\captionof{figure}{\textbf{Which fields cross the cutoff?} Darker bins contain more fields. Lines mark the verification thresholds. Orange regions show decisions that change, with their share below. Source varies the incident field. Weak uses $\alpha=.02$.}
\label{fig:audit_comparison}
}

\paragraph{A targeted test of equal pressure risk.}
For each of three Darcy Fourier neural operators (FNOs) we screen 257 bases on 5,000 calibration fields. Both Spearman correlations with pressure error must reach $.10$ and differ by at most $.03$. We also require $|\Delta R|\le .001$. We select the pair with the largest discharge gap and call the better policy A. We freeze both policies before generating 20,000 test fields. This is a targeted stress test. The median absolute gap across eligible pairs is $.022$--$.028$ pp (Appendix~\ref{app:outlet}).

\begin{table}[!htbp]
\centering
\caption{\textbf{Pressure screening and discharge recovery on 20,000 new Darcy fields.} Mean over three frozen FNOs. The first four metrics use 4,000 solves per model. Misses and tail mass concern pressure. Gain and regret use measured solve costs under the same $7.3245$ s cap. Discharge uses absolute relative loss. Bold marks the better mean.}
\label{tab:outlet}
\resulttableformat
\begin{tabular*}{\textwidth}{@{\extracolsep{\fill}}lrrrrrr@{}}
\toprule
& \multicolumn{4}{c}{Fixed number of checks} & \multicolumn{2}{c}{Discharge at fixed time}\\
\cmidrule(lr){2-5}\cmidrule(l){6-7}
Policy & Pressure $R$ & Discharge (\%) & Misses (\%) & Tail left (\%) & Gain (pp) & Regret (pp)\\
\midrule
A & \textbf{.97401} & \textbf{2.624} & \textbf{65.97} & \textbf{64.36} & \textbf{.712} & \textbf{.539}\\
B & .97417 & 2.768 & 66.91 & 65.63 & .596 & .655\\
\bottomrule
\end{tabular*}
\end{table}

\paragraph{What survives the match?}
Two $97.5\%$ intervals target joint $95\%$ coverage. The interval for $R_B-R_A$ is $[-.00174,.00191]$, inside the planned $\pm.005$ margin. At equal coverage the shared cases cancel. For accepted sets $A,B$ and discharge losses $l$,\begin{equation}\bar l_B-\bar l_A=\frac{|A\setminus B|}{|A|}\left(\bar l_{B\setminus A}-\bar l_{A\setminus B}\right).\label{eq:screening_exchange}\end{equation}Identical sets give zero gap. The exchanges affect $45.6\%$ of solver slots. Across models, these fields occupy $5{,}477$ of $48{,}000$ retained slots per policy. Weighting their loss difference by this fraction gives $0.144$ pp $[0.132,0.157]$ in favor of A. All three models agree. Resampling both models and fields gives $[.102,.200]$ pp, while the pressure interval widens to $[-.00288,.00324]$, inside the planned margin. At equal CPU time, A removes $.712$ pp of discharge error and B removes $.596$ pp, a $19.4\%$ relative gain (Table~\ref{tab:outlet}).

\section{Does the Best Score Transfer Across Losses?}
\label{sec:screening}
\label{sec:cost}

\paragraph{Four tasks, eight rankings.}
We freeze three learned predictors per task and compare eight scores on each predictor's outputs (Table~\ref{tab:transfer_dispatch}). The Darcy model corrects an FNO, the dielectric model predicts a pulse, and the vorticity and phase models correct one midpoint or splitting step. Across 14 settings, the ordering of KFAC and LUNO depends on the predictor. For $32^2$ vorticity, KFAC trails LUNO by $.42$ pp on field loss. When the predictor learns a correction to an FNO, KFAC leads by $2.81$ pp. With a midpoint start on $64^2$, the gap reaches $6.08$ pp $[4.12,8.05]$ across five fits after adjustment over all settings (Appendix~\ref{app:native}).

\paragraph{What does a request return?}
A separate client sends 50 batches of 20 generated Darcy inputs to a service that predicts, scores and solves four cases. KFAC and LUNO disagree on 118 of 1,000 assignments yet differ by only $.15$ pp in pressure recovery $[-.62,.85]$. In a separate load test, increasing concurrency from one to eight preserves the returned fields while raising 95th-percentile latency from 66 to 488 ms (Appendix~\ref{app:serving}).

\paragraph{A different loss on the same decisions.}
The defect has the largest mean field gain in all four tasks. It also leads on discharge, but LUNO leads on pulse intensity, KFAC on kinetic energy and ensemble spread on free energy. These are sample rankings. Of eight defect versus KFAC differences, only field gains on pulse, vorticity and phase exclude zero after adjustment (Appendix~\ref{app:dispatch}). The fixed quota isolates ranking quality. A defect that requires an extra time step may be expensive to use.

\paragraph{Does the quota explain the ranking?}
We repeat the comparison with quotas of $5$, $10$, $20$, $30$ and $40\%$. The defect has the highest mean field gain in 19 of 20 task--quota pairs and the highest observable gain in four, all on Darcy. The quotas reuse the same fields. On pulse intensity, LUNO leads through $20\%$ and KFAC at both larger quotas. The supplement lets readers supply a new ranking and repeat the comparison.

\begin{table}[!htbp]\centering
\caption{\textbf{Which score recovers the most loss at a fixed quota?} Entries are percentages of initial loss removed by checking 20\% of cases, averaged over three fits. $F$ denotes field loss. Each adjacent column measures the same checks on a physical observable. Bold marks the largest mean. Random checks recover 20\% in expectation.}
\label{tab:transfer_dispatch}
\resulttableformat
\setlength{\tabcolsep}{2pt}
\begin{tabular*}{\textwidth}{@{\extracolsep{\fill}}lrrrrrrrr@{}}
\toprule
&\multicolumn{2}{c}{Darcy}&\multicolumn{2}{c}{Pulse}&\multicolumn{2}{c}{Vorticity}&\multicolumn{2}{c}{Phase field}\\
\cmidrule(lr){2-3}\cmidrule(lr){4-5}\cmidrule(lr){6-7}\cmidrule(lr){8-9}
Score & $F$ & Discharge & $F$ & Intensity & $F$ & Kinetic energy & $F$ & Free energy\\\midrule
Test fields / checks &\multicolumn{2}{c}{500 / 100}&\multicolumn{2}{c}{500 / 100}&\multicolumn{2}{c}{300 / 60}&\multicolumn{2}{c}{100 / 20}\\
Field error (\%) &\multicolumn{2}{c}{0.881}&\multicolumn{2}{c}{3.03}&\multicolumn{2}{c}{0.362}&\multicolumn{2}{c}{0.033}\\\midrule
LUNO &22.01&20.73&20.00&\textbf{25.37}&22.89&19.25&19.72&20.31\\
Diagonal &22.00&20.85&19.78&24.93&22.44&18.98&19.81&20.19\\
KFAC &22.31&20.55&26.23&25.00&28.99&\textbf{22.10}&20.09&21.17\\
SNGP &22.07&22.29&25.87&24.16&29.15&21.62&19.96&20.84\\
MC dropout &22.42&20.47&18.41&18.74&25.62&21.22&20.06&20.35\\
Ensemble &22.49&20.13&27.27&23.74&28.47&21.56&19.87&\textbf{21.30}\\
\midrule
Output roughness &21.58&22.15&18.12&17.81&15.25&18.72&20.59&19.58\\
Physical defect &\textbf{24.01}&\textbf{25.11}&\textbf{27.84}&23.93&\textbf{30.51}&21.45&\textbf{20.69}&21.20\\
\bottomrule
\end{tabular*}\end{table}

\paragraph{Does a cheap score add information?}
We next compare 15 low-cost policies on separate EM and Darcy cohorts, using the same labeled cases within each task. The baseline regresses error on input contrast, roughness and occupied area. We add the threshold entropy from Section~\ref{sec:representation} and measure the change in retained field error at $80\%$ coverage (Appendix~\ref{app:darcy_transfer}).

\CubeInlineEvidence[.49]{%
On EM with 1,000 labels, entropy alone changes $13.68\%$ of decisions compared with input ridge, and the fields accepted only by entropy have higher error ($0.813$ versus $0.780$ on the fields accepted only by input ridge). The paired ratio gap is $+0.00382$, with a shared-field bootstrap interval of $[0.00002,0.00792]$.

Adding entropy to input ridge changes $0.24\%$ of decisions, with a gap of $+0.00003$ ($[-0.00042,\allowbreak 0.00088]$). We fix the five EM models and refit neither score during resampling. Figure~\ref{fig:icml_screening_disagreement} compares the incremental effect across tasks.

\textbf{Does the incremental effect transfer?}\enspace
With the same three descriptors and 1,000 labels, adding entropy changes $7.00\%$ of Darcy decisions. Its retained ratio falls by $0.00113$ (paired 95\% interval $[-0.00599,0.00220]$). Severe misses change by $-1.00$ pp $[-6.08,3.25]$. The larger turnover than on EM gives no clear advantage on either endpoint.

}{%
\includegraphics[width=\linewidth]{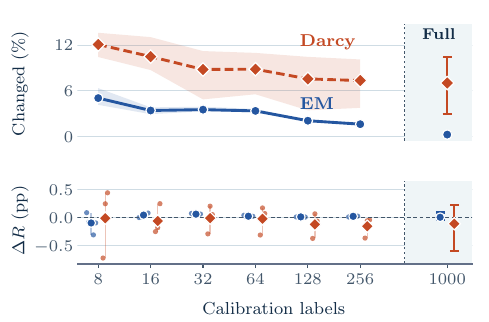}
\captionof{figure}{\textbf{What changes when ridge adds entropy?} Top, mean disagreement with the three-input ridge. Bands and vertical lines span models. Below, thin lines span model gaps and large symbols mark means. Whiskers at 1,000 labels are paired 95\% field intervals. Negative $\Delta R$ favors adding entropy.}
\label{fig:icml_screening_disagreement}
}

\paragraph{Do stronger scores recover more error?}
Five FNOs per grid achieve $0.720\%$ and $0.417\%$ mean one-step error on periodic vorticity. Each score selects 400 of the same 2,000 forecasts per model for exact replacement (Table~\ref{tab:flow_scores}).

\begin{table}[!htbp]
\centering
\caption{\textbf{One-step verification with 400 checks.} Entries give the percentage of total loss removed, averaged over five predictors. The first three policies share 1,000 labeled fields. MC uses separate dropout networks. Spread uses the five predictors. The defect evaluates the vorticity equation at both ends of the forecast interval. Bold marks the highest mean.}
\label{tab:flow_scores}
\resulttableformat
\begin{tabular*}{\textwidth}{@{\extracolsep{\fill}}lrrrrrr@{}}
\toprule
&\multicolumn{3}{c}{$32^2$ vorticity}&\multicolumn{3}{c}{$64^2$ vorticity}\\
\cmidrule(lr){2-4}\cmidrule(lr){5-7}
\headcell{Score}&Field&Energy&Enstrophy&Field&Energy&Enstrophy\\\midrule
Observable ridge &24.08&23.36&23.81&25.31&22.81&23.20\\
Ridge with entropy &24.12&23.29&23.89&25.38&22.77&23.34\\
Intermediate probe &23.60&22.60&22.84&24.88&23.18&23.35\\
\midrule
Last-layer variance &24.22&23.42&24.00&25.18&23.19&23.61\\
MC dropout &23.69&22.52&22.83&24.53&23.25&23.58\\
Ensemble spread &24.17&\textbf{24.38}&\textbf{24.84}&\textbf{26.06}&\textbf{24.76}&25.23\\
Equation defect &\textbf{25.72}&23.46&24.21&25.92&24.71&\textbf{25.46}\\
\bottomrule
\end{tabular*}
\end{table}

\paragraph{A matched label budget.}
At 1,000 labels, adding entropy changes field gain by less than $.08$ pp. At eight labels the probe beats observable ridge on both grids, averaging over 20 calibration draws. By 16 labels ridge leads on both. The probe sees full labeled fields while ridge needs scalar errors.

\section{What Can the Solver Recover?}
\label{sec:verification_value}

\begin{figure}[!htbp]
\centering
\includegraphics[width=\textwidth]{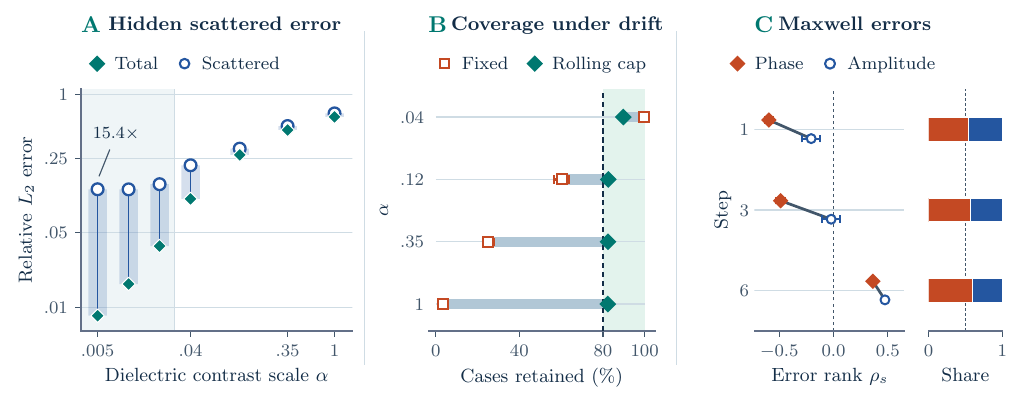}
\caption{\textbf{Physical checks depend on the target and budget.} \textbf{A} At the lowest contrast, relative scattered error is 15.4 times total error. Shading marks the low-contrast predictor. \textbf{B} The rolling admission cap keeps coverage above 80\% in each contrast block. Whiskers give replay SD. \textbf{C} In Maxwell forecasts, bars split squared error into phase and amplitude. Points compare their correlations with entropy (mean $\pm$ SD over three models).}
\label{fig:physics_closure}
\end{figure}

\paragraph{Choose the physical quantity to verify.}
At weak dielectric contrast, one-pass total-field error reaches $0.83\%$ even though the scattered component has $12.8\%$ error (Figure~\ref{fig:physics_closure}A). Normalizing the residual by the predicted scattered-field norm raises scattered-error ranking from $0.433$ with entropy to $0.795$ (Appendix~\ref{app:physics_controls}). At full contrast, Green reconstruction gives an exterior residual of $3\times10^{-6}$ with $55.9\%$ field error. The exterior equation cannot detect an incorrect source inside the material (Appendix~\ref{app:physics_controls}).

\paragraph{One forecast, three verification targets.}
At each step we recompute the variance across five rollouts. We compare it with the mean trapezoidal equation defect accumulated along each predictor's trajectory. A check replaces the forecast at the requested horizon. We evaluate relative field error and absolute relative errors in kinetic energy and enstrophy (Appendix~\ref{app:flows_new}).

\begin{figure}[!htbp]
\centering
\includegraphics[width=.94\textwidth]{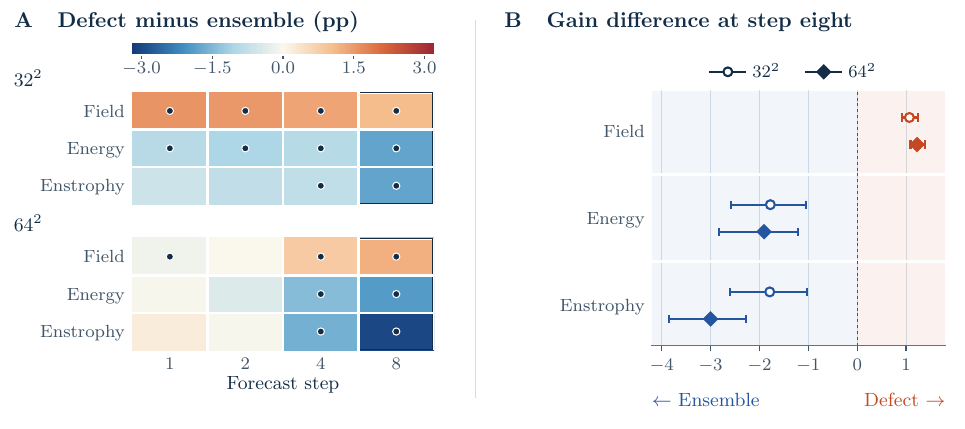}
\caption{\textbf{The preferred score changes with the physical target.} Cells show the gain difference in percentage points. Dots mark pointwise 95\% intervals excluding zero. The outlined columns correspond to panel B. Intervals use 4,000 paired resamples of the initial conditions with reranking on each draw.}
\label{fig:target_reversal}
\end{figure}

The preferred score depends on what the verifier measures (Figure~\ref{fig:target_reversal}). At step eight on $64^2$, the defect recovers $1.22$ pp more field loss $[1.09,1.38]$ than ensemble spread, yet recovers $1.91$ pp less kinetic energy loss and $3.00$ pp less enstrophy loss. All three signs recur on $32^2$. Among the worst 20 fields on $64^2$, the defect leaves $4.95\%$ of the field loss and spread leaves $36.61\%$. A translation illustrates why spatial errors and integral errors can diverge. Translating a periodic field changes pointwise values while preserving both quadratic integrals.

\paragraph{Which uncertainties survive a rotation?}
For compact Darcy and three-dimensional Allen--Cahn operators, we linearize with respect to every parameter~\citep{magnani2025luno}. With $0.104\%$ mean phase-field error, rotating the parameter coordinates preserves every decision under the dense precision matrix. Retaining only its diagonal changes $7.93\%$ of decisions on average across three trained models. The dense score captures only $15.43\%$ of free-energy loss when checking $20\%$ of cases. Invariance alone does not ensure utility (Appendix~\ref{app:phase3d}).

\paragraph{Scoring the quantity that matters.}
Let $C$ denote the linearized covariance of a predicted field $u$ and $a=\nabla_u Q(u)$ for a scalar quantity $Q$. For a nonzero target we replace the mean field variance with
\begin{equation}
 s_Q(u)=\frac{a^\top C a}{Q(u)^2}.
\end{equation}
This first-order approximation to relative variance weights field fluctuations by their effect on $Q$. On 500 fresh $64^3$ cases, the frozen $32^3$ models achieve $0.102\%$ field error. Ranking by field variance removes $13.17\%$ of free-energy loss. Ranking by free-energy variance removes $25.55\%$ with the same 100 checks. The corresponding change on fresh $32^3$ inputs is $14.68\%$ to $26.19\%$. Projecting a diagonal precision approximation instead reduces $64^3$ recovery from $21.59\%$ to $11.49\%$. With the same training recipe on a second GPU, dense projection again improves recovery ($14.92\%$ to $23.87\%$), while diagonal projection reduces it ($21.81\%$ to $14.47\%$). These opposite changes implicate the covariance approximation in the value of projection (Table~\ref{tab:phase_transfer} and Appendix~\ref{app:deadline}).

\subsection{Screening when corrections have a cost}
\label{sec:cost_aware_verification}

For field error $e_i(m)$ after $m$ work units, let $e_i(0)$ denote the unverified error. Under budget $B$ the retrospective oracle maximizes the absolute reduction
\begin{equation}
 \max_{\{m_i\}:\,\sum_i m_i\le B}
 \frac{1}{n}\sum_{i=1}^{n}\bigl[e_i(0)-e_i(m_i)\bigr].
 \label{eq:budgeted_correction}
\end{equation}
Dividing by mean initial error gives $G_\ell$ in Eq.~\eqref{eq:gain}. If all checks cost the same, exact replacement favors the largest errors. With partial solves, the oracle needs each cost--error curve. We measure regret as its improvement minus the policy's improvement on the same action set.

\begin{figure}[!htbp]
\centering
\includegraphics[width=.90\textwidth]{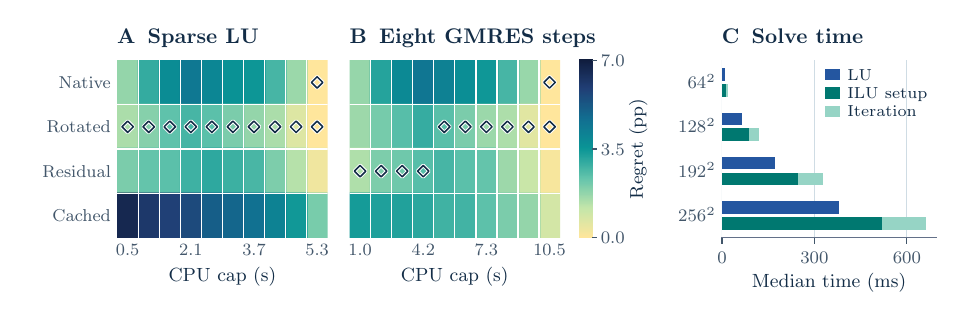}
\caption{\textbf{Regret at matched CPU budgets.} Darker cells indicate larger gaps to the optimal subset. Diamonds mark the lowest regret at each cap, including ties. Cached defect reuses existing factors. Panel C compares median LU time with eight GMRES steps including ILU setup.}
\label{fig:clock}
\end{figure}

\CubeInlineEvidence[.47]{%
\textbf{Reuse the preconditioner to score remaining error.}\enspace
For full-contrast scattering we use the inaccurate field to test numerical repair (Figure~\ref{fig:verification_cost}A). Once the verifier has built the incomplete factorization $M$, applying it to the residual estimates the remaining correction. After two steps from zero, the retained/full error is $0.440$ with this score and $0.490$ with the equation residual. On the same 512 fields, Spearman correlation rises from $0.955$ to $0.993$.

\textbf{Charge the cost that determines the decision.}\enspace
In a fresh timed replay on 512 fields, sparse LU takes $10.08$ ms median per field. Building the preconditioner to score all cases costs $7.22$ s in total, more than solving the batch directly. With $1.056$ s and precomputed native and rotated scores, each ranking buys 102 solves and removes $13.86$ and $14.90$ pp of mean error. The retrospective optimum removes $16.80$ pp. The unpreconditioned residual buys 95 solves and removes $14.48$ pp (Figure~\ref{fig:clock}).
}{%
\includegraphics[width=\linewidth]{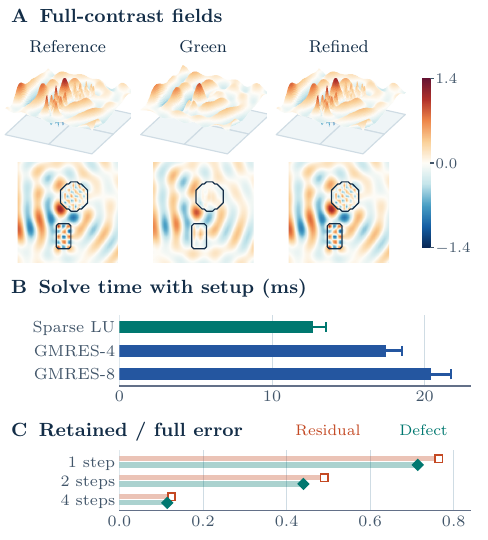}
\captionof{figure}{\textbf{Verification at full dielectric contrast.} \textbf{A} Real fields on a common scale for the lower-median Green case, before and after eight Krylov steps. Contours mark the material. \textbf{B} Median CPU time through factorization and solution for 512 fields. Ticks mark the 90th percentile. \textbf{C} Screening after zero-start corrections at 80\% coverage.}
\label{fig:verification_cost}
}

\begin{table}[!htbp]\centering\caption{\textbf{Mixed arrivals with cached solver setup.} Loss removed (\%) at matched mean cost and under a fixed refill per arrival. A dash marks unreachable spend. The final two columns show actual cost and gain.}\label{tab:stream_fresh}\resulttableformat\setlength{\tabcolsep}{1.7pt}
\begin{tabular*}{.85\linewidth}{@{\extracolsep{\fill}}lrrrr@{}}
\toprule
&\multicolumn{2}{c}{Matched cost}&\multicolumn{2}{c}{2 ms refill}\\
\cmidrule(lr){2-3}\cmidrule(lr){4-5}
Score&0.5 ms&2 ms&ms&Gain\\\midrule
Random&1.08&4.32&1.590&3.76\\
Residual&0.15&1.37&1.749&1.19\\
Arrival order&0.27&5.17&1.779&4.93\\
Initial error&0.06&0.96&1.765&0.82\\
Contrast group&\textbf{3.62}&---&0.566&5.06\\
Predicted gain&0.98&\textbf{9.36}&1.672&\textbf{8.24}\\
Gain / time&2.39&---&0.646&5.55\\
\bottomrule\end{tabular*}\end{table}

\paragraph{Which arrivals consume the budget?}
A fixed threshold retains $99.7\%$ of the first contrast block and $3.5\%$ of the last (Figure~\ref{fig:physics_closure}B). In the original replay, mixing directs four in five residual requests to the highest contrast. A correction there costs 33.29 ms and recovers $.051$ error on average. At the second contrast, 11.70 ms recovers $.221$.

\paragraph{Can we predict what a solve will recover?}
We fit ridge regression on three batches to estimate the error reduction and time for each of eight actions (4 to 32 iterations). A fourth batch sets the admission threshold. We compare the action with greatest predicted gain to the one with greatest predicted gain per time. The replay charges observed scoring and solver costs, reuses cached factors and excludes common inference. A partial restart consumes time but returns the last completed iterate.

\paragraph{Equal spending or equal supply?}
Each of twelve new batches contains 512 fields at four contrasts. We permute arrivals 24 times per batch. To match mean spending we mix adjacent refill rates, with no extrapolation. Our planned gain-per-time comparison at 2 ms is unavailable because that policy spends at most $0.646$ ms (Table~\ref{tab:stream_fresh}). At a common 2 ms refill, it spends less than half as much as the gain policy and removes $5.55\%$ versus $8.24\%$.

At 2 ms of matched mean spend, residual screening recovers $5.19\%$ under increasing contrast and $1.37\%$ after mixing. In the mixed stream random requests recover $4.32\%$ and predicted gain recovers $9.36\%$. This secondary difference of $5.05$ pp $[4.75,5.35]$ uses 4,000 paired resamples of whole batches. Choosing the refill mixture on the other eleven batches preserves the advantage in all twelve held-out batches. Individual batch costs range from 1.67 to 2.24 ms per arrival (Appendix~\ref{app:fresh_stream}).

\section{When Is Screening Worth Its Cost?}
\label{sec:physics}

\paragraph{A check can cost more than a full batch.}
For 100 host inputs at $64^2$, an A100 returns all direct solutions in 56.62 ms at the median. Checking twenty cases takes 62.93 ms with the defect and 82.23 ms with the ensemble. By 80 ms the defect recovers $25.87\%$ of loss and the ensemble returns no batch. On a second GPU the defect saves time with double-precision solves at this size. Full solves win at all four sizes in single precision (Appendix~\ref{app:deadline}).

\paragraph{Workload at a fixed miss tolerance.}
We calibrate to miss at most $10\%$ of severe cases using a one-sided $95\%$ binomial bound. At step eight on $64^2$, the defect bypasses $57.77\%$ of forecasts and misses $4.17\%$ of severe cases. Ensemble spread bypasses only $24.22\%$ at a similar miss rate of $3.91\%$ (Table~\ref{tab:risk_new}).

On a public U-Net from The Well~\citep{ohana2024well}, a $45^\circ$ rotation cuts severe misses from 12 to 5. At eight new frequencies both policies miss 154 of 202 severe windows (Appendix~\ref{app:external}).

\paragraph{How cheap must scoring be?}
With 200 solves for 1,000 fields, charging $1/20$ of a solve per score leaves 150 checks. Darcy roughness then recovers $19.63\%$, below random selection. At $1/100$ it recovers $24.10\%$ (Figure~\ref{fig:prices}).

\paragraph{When solves are expensive.}
For $96^3$ diffusion, the median solve takes 5.66 s. The median solve-to-residual cost ratio is 447. At one fifth of total solve time, conductivity variation removes $35.97\%$ of the initial numerical error and the residual removes $32.65\%$ (Appendix~\ref{app:fresh_stream}).

\FloatBarrier
\paragraph{Can validation identify the better score?}
With 32 labels we select among the eight scores in Table~\ref{tab:transfer_dispatch} on each of 20 shared subsets. Selecting for free energy instead of field loss raises mean test recovery of free-energy loss from $19.74\%$ to $21.35\%$. For kinetic energy, recovery falls from $21.49\%$ to $21.37\%$. The best test score need not be identifiable from a small calibration sample.

\section{Conclusion}
\label{sec:discussion}
\label{sec:conclusion}

Matching pressure risk leaves a discharge gap on the exchanged fields. Projecting uncertainty onto free energy helps only with a suitable covariance estimate. Under a time limit, the largest errors can yield the least improvement. We recommend comparing policies on the loss their corrections remove, charging for scoring and timing a full solve whenever feasible.

\section*{Impact Statement}
Screening can direct costly verification toward inaccurate surrogate predictions. A false low-risk score can leave a consequential field error undetected. In applications where a missed error matters, users should audit unchecked cases against the physical quantity that guides the decision and reserve capacity for independent checks.

\section*{AI Disclosure Statement}
Generative AI assisted with manuscript drafting and editing, analysis code, and the interpretation of experimental results. We checked reported values against saved runs and per-field data, and tested the paired screening calculations before incorporating their results. The authors are responsible for the final manuscript, code, and scientific claims.

\begingroup
\setlength{\emergencystretch}{1em}

\endgroup

\FloatBarrier
\appendix
\CubeAppendixLayout

\section{Paired evaluation on fixed predictions}
\label{app:utility}
Table~\ref{tab:cohorts} identifies the fixed predictions used for the queue comparisons. Choose the physical loss and its calibration cutoff, run both decision rules on the same fields, then measure the change in loss after the permitted corrections. The unit of comparison is a field for fixed quotas, a batch for deadlines and an arrival sequence for partial solves.

\begin{table}[!htbp]
\centering
\caption{\textbf{Prediction accuracy and size of the verification queue.} Mean relative field error in percent. Test cases and checks are per predictor. The last two rows use the same public checkpoint. Checks assume a fixed 20\% quota, before introducing any timing constraints.}
\label{tab:cohorts}
\resulttableformat
\begin{tabular*}{.97\linewidth}{@{\extracolsep{\fill}}lrrrrrr@{}}
\toprule
Cohort & Grid & Models & Calibration & Test & Error (\%) & Checks\\
\midrule
Darcy, pressure and flux & $32^2$ & 3 & 1,000 & 1,000 & .907 & 200\\
Darcy, outlet discharge & $32^2$ & 3 & 5,000 & 20,000 & .911 & 4,000\\
Vorticity, rotation & $32^2$ & 3 & 1,000 & 1,000 & .688 & 200\\
Vorticity, one step & $32^2$ & 5 & 1,000 & 2,000 & .720 & 400\\
Vorticity, one step & $64^2$ & 5 & 1,000 & 2,000 & .417 & 400\\
Short-time waves, mixed & $64^2$ & 1 & 1,000 & 4,000 & .425 & 800\\
The Well, initial & $1024\!\times\!256$ & 1 & 120 & 120 & 1.302 & 24\\
The Well, extension & $1024\!\times\!256$ & 1 & 120 & 240 & 2.334 & 48\\
\bottomrule
\end{tabular*}
\end{table}

\paragraph{Which comparisons hold the predictor fixed?}
The two Darcy tests, vorticity rotations and public wave rotations change only the scoring rule within each model. Replacing a network or averaging several predictions also changes the underlying error distribution. We report these system comparisons separately from paired effects. A short-time wave propagator with fitted polynomial coefficients serves as a physical control. The full-contrast scattering experiments stress numerical correction from inaccurate initial states.

\paragraph{Risk and recovery.}
If the solver replaces each selected prediction by its reference, the fraction of initial loss removed is $1-(1-b/n)R$ for $b$ checks among $n$ fields. At equal coverage, this is a rescaling of retained risk. A second target or a partial correction supplies additional information. For a fixed threshold, estimate coverage on independent cases by the fraction accepted. The fraction of those accepted cases above the severity cutoff answers a different question from the fraction of all severe cases missed. Report the first conditional rate only when there are accepted cases.
\label{app:proofs}

We apply this calculation to the public checkpoint in Appendix~\ref{app:external}. The pressure experiment separates an interior flux norm from a boundary integral.
\subsection{What is lost on the exchanged cases?}
Write $F$ and $F'$ for the two sets sent to the solver, each of size $b$, and $w_i=\mathbf{1}_{i\in F}-\mathbf{1}_{i\in F'}$. Positive $w_i$ identifies a field that loses verification. We report $b$, $d=\sum_i |w_i|/n$, the fraction $nd/(2b)$ of replaced slots, and the two retained ratios. For any nonnegative case loss $l$, the change in retained mean is
\[
 \Delta\bar l_{\rm keep}=\frac{\sum_i w_i l_i}{n-b}.
\]
Only exchanges across the threshold contribute. Equal aggregate field risk constrains this inner product for $l=e$ alone. In particular, exact replacement in Eq.~\eqref{eq:gain} gives $\Delta G_e=-(1-b/n)\Delta R$, so reporting that gain alone cannot resolve a question about tail harm. For partial correction replace $e_i$ in the gain calculation by the observed reduction $e_i(0)-e_i(m)$.

\paragraph{When can a matched risk protect a second target?}
\begin{proposition}[Transfer across losses]
\label{prop:loss_transfer}
Fix two queues of size $b<n$ with $m$ cases exclusive to each. Write $D(v)=w^\top v/(n-b)$ for the difference in retained means. Suppose $|D(e)|\le\epsilon$. For a vector $v$, let $S_m(v)$ be the sum of its $m$ largest entries less the sum of its $m$ smallest, with $S_0=0$. Then
\[
 |D(l)|\le \inf_{\beta\in\mathbb R}
 \left\{|\beta|\epsilon+\frac{S_m(l-\beta e)}{n-b}\right\}.
\]
For $1\le m\le\min(b,n-b)$ this equals the largest absolute loss gap when one allows mixtures of queue pairs with $m$ exchanges and requires the field constraint only in expectation.
\end{proposition}
\begin{proof}
For every slope $\beta$, decompose $D(l)=\beta D(e)+D(l-\beta e)$. Assigning the $m$ positive entries of $w$ to the largest residuals and the $m$ negative entries to the smallest maximizes the second term. The remaining $n-2m$ indices contain enough cases to fill the $b-m$ common positions. Reversing the queues gives the opposite sign. This proves the bound. For tightness, maximize expected $D(l)$ over a probability vector on the finitely many ordered queue pairs, subject to both signs of the expected field gap being at most $\epsilon$. The program is feasible by symmetry and bounded. With nonnegative dual multipliers $u,v$, the dual objective is $(u+v)\epsilon+\max_w D(l-(u-v)e)$. At fixed $\beta=u-v$ the least possible sum is $|\beta|$. The residual ordering above and finite linear programming duality give the stated equality.
\end{proof}

In particular, if $|l_i-\alpha-\beta e_i|\le\delta$ on every exchanged case, then $|D(l)|\le |\beta|\epsilon+2m\delta/(n-b)$. The constant cancels. For normalized pressure risk use $\epsilon=\bar e|\Delta R|$. This is a deterministic diagnostic on labeled data. A rotation family need not realize the extremal ordering. Taking $l$ to be the attainable reduction after refinement gives the analogous comparison of whole-batch gains after multiplying by $(n-b)/n$.

Let $T_i=\mathbf{1}[e_i>q_{.90}^{\rm cal}]$. Miss risk divides the number of retained severe cases by $\sum_i T_i$. Tail mass divides the sum of their errors by $\sum_i e_iT_i$. With $s$ severe cases, even the best queue misses at least $(s-b)_+$ of them. Subtracting this floor gives severe-count regret. In the second Helmholtz cohort both policies attain the floor of 154 misses, while their retained tail masses differ by 2.58 pp. No ranking change alone could reduce the count further.

\begin{table}[!htbp]
\centering
\caption{\textbf{Loss on exchanged cases.} Rotated minus native, in percentage points. Brackets give shared-case 95\% intervals. Physical loss is mean retained relative error for the named component. A negative value favors rotation.}
\label{tab:exchanged}
\small
\begin{tabular}{@{}lrrr@{}}
\toprule
Cohort and component & Miss risk & Tail mass & Physical loss \\
\midrule
EM, phase & $4.98\,[-3.43,12.20]$ & $5.57\,[-2.99,12.61]$ & $-0.064\,[-0.252,0.101]$\\
Darcy, flux & $1.10\,[-2.06,2.62]$ & $0.93\,[-2.12,2.43]$ & $-0.016\,[-0.034,-0.006]$\\

\bottomrule
\end{tabular}
\end{table}

The EM readout rotates adjacent detail sites by $30^\circ$ along $x$ and leaves the prediction path untouched. All five calibration signs reverse. Phase loss is the square root of complex spectral squared error less squared magnitude error, divided by the reference norm on the evaluation crop. For Darcy we concatenate interior face differences in both directions weighted by harmonic mean conductivity and measure their relative norm error. We recompute the queues in 2,000 resamples of test cases, sharing indices across fitted models and fixing calibration. Figure~\ref{fig:audit_comparison} uses this joint replay. Intervals are pointwise, conditional on the fitted operators. The $\pm.0025$ risk and $\pm2$ pp miss tolerances for the richer ridge fit are exploratory. The discharge test below uses a separate, prespecified pressure margin.

\paragraph{Rank maps in Figure~\ref{fig:audit_comparison}.}
Within each predictor we rank every field twice. We place the two percentiles in a $15\times15$ grid, normalize counts within each model and average the grids. Each axis splits at the realized quota, with exactly the same number of fields above each cutoff. The two off-diagonal regions count opposite directions of exchange. Both palettes use the same $\log(1+1000p)$ intensity for bin mass $p$. Signs are fixed on calibration. Only the EM comparison reorients the rotated score separately.

The source test uses three fixed $64^2$ media at $k_0=40$. A source combines 48 transverse sine modes with independent standard Gaussian weights. A rank-16 linear predictor fits the complex response on a $48^2$ crop using 1,024 training sources. Each medium uses the same 1,000 calibration and 1,000 test sources. The weak-scattering control uses 384 test geometries at $\alpha=.02$. Both apply a fixed $45^\circ$ rotation. Their paired 95\% intervals for the fraction exchanged are $[19.13,22.20]\%$ and $[3.47,7.81]\%$. The corresponding retained-risk changes are $+.03$ pp $[-1.21,1.21]$ and $-.71$ pp $[-1.69,.01]$.

\paragraph{High-accuracy Darcy evaluation.}
\label{app:fno}
The coefficient is $a(x)=\exp(0.5g(x))$ where $g$ is a standard-deviation-normalized Gaussian field smoothed at length $0.15$ in the unit square. We solve $-\nabla\cdot(a\nabla u)=1$ with zero Dirichlet values using harmonic means of adjacent conductivities on interior faces on $32\times32$ interior nodes. Training, validation, calibration, and test use separate cohorts of 4,096, 512, 1,000, and 1,000 fields. Sparse direct reference residuals are below $7\times10^{-14}$. We train three FNOs with four width-32 blocks and ten modes per axis for 24 epochs, then select each checkpoint using validation relative error. Multiplication by $x(1-x)y(1-y)$ enforces the zero boundary. Inference uses one forward pass and no reference field or solver. The three test mean errors are $0.896\%$, $0.894\%$, and $0.931\%$. Solving once with constant coefficient and reusing that field for every test case gives $16.74\%$ mean error.

The entropy readout uses channel RMS in the 32 features before the last linear projection, the 85th percentile, and temperature $0.2$. We test six shared neighboring-channel pair rotations and eight seeded dense orthogonal matrices. Counter-rotating the projection preserves the prediction to $6\times10^{-8}$ maximum absolute difference. Per candidate and model, a calibration sign orients entropy. We retain candidates within $0.03$ Spearman and $0.004$ retained/full error of the native score on calibration, then choose the largest calibration disagreement. Those tolerances are selection rules. The test is held out. A shared-field bootstrap conditions on the fitted scores, preserving the three predictions for each resampled geometry.

We score errors at 80\% coverage, using identical subsets of 8--256 calibration examples for 20 repeats and all 1,000 at the reference budget. Tested policies include four input statistics, six mask or feature summaries, and four ridge fits. Input ridge uses log-coefficient range, roughness, area with $\log a>0.25$, and mean coefficient. Observable ridge adds the predicted field's RMS and roughness. Severe error is defined per model using its calibration 90th percentile, and the denominator of the missed-severe fraction is all severe test cases for that model. At 1,000 labels, adding entropy to observable ridge changes the missed fraction by $+1.16$ percentage points (paired 95\% interval $[-0.81,+3.01]$). The corresponding input-only change is $-3.13$ points (interval $[-7.31,+1.76]$). These intervals concern the tested learners and label budget.

\subsection{An independent test of pressure and discharge}
\label{app:outlet}
We fixed the following protocol locally before generating the two new cohorts. The three Darcy predictors and data distribution are the same as for the pressure experiment above. With mesh spacing $h=1/33$, the last interior column at $x=1-h$ is adjacent to a zero Dirichlet boundary. Conductivity on each boundary face is that of its adjacent cell. Integrating the discrete outward flux cancels the factor $1/h$ in the normal derivative:
\[
 Q_E(u)=h\sum_{j=1}^{32}a_{j,32}\frac{u_{j,32}}{h},
 \qquad l_E=\frac{|Q_E(\hat u)-Q_E(u)|}{|Q_E(u)|}.
\]
This scalar loss differs from the interior face-vector metric in Table~\ref{tab:exchanged}. The pressure norm weights all cells equally. Discharge depends on just one column and on the sign and conductivity of each local error.

\paragraph{Reading the outlet profiles.}
At position $j$ the profile in Figure~\ref{fig:icml_teaser} averages $|a_{j,32}(\hat u_{j,32}-u_{j,32})|/|Q_E(u)|$ over the exclusive group. All traces use the same horizontal scale in percent. The discharge loss sums signed contributions before taking the absolute value. Consequently, the sum of the 32 profile values bounds the mean loss from above, including contributions that cancel in the net flux.

\paragraph{Selection and independent evaluation.}
We draw independent coefficients for calibration and test using seeds 26121201 and 26121202. The 257 bases comprise identity and Gaussian QR draws with positive triangular diagonal (seed 71021). Each FNO uses the same library, original entropy rule and its own calibration signs. On 5,000 calibration fields we require both oriented pressure correlations to be at least $.10$, their difference at most $.03$ in magnitude and $|\Delta R|\le .001$. Among eligible pairs we maximize the absolute discharge gap, ordering A before B by increasing calibration loss. Counter-rotating the decoder changes test outputs by at most $6\times10^{-8}$ in absolute units.

\begin{table}[!htbp]
\centering
\caption{\textbf{Selection and transfer by trained FNO.} The typical gap is the median absolute test discharge gap over all eligible pairs within a model. Signed test differences are B minus A. $\Delta l_E$ compares retained mean discharge losses.}
\label{tab:outlet_seeds}
\small
\begin{tabular}{@{}lrrrrrr@{}}
\toprule
Seed & Bases A/B & Eligible pairs & Changed (\%) & $\Delta R$ & $\Delta l_E$ (pp) & Typical (pp)\\
\midrule
0 & 109/75 & 2,452 & 15.59 & $-.00209$ & .130 & .023\\
1 & 118/226 & 2,377 & 20.44 & $+.00050$ & .107 & .022\\
2 & 49/199 & 1,646 & 18.74 & $+.00204$ & .196 & .028\\
\bottomrule
\end{tabular}
\end{table}

We resample 20,000 test coefficients with replacement 4,000 times (seed 71022), rebuilding queues within each model and sharing draws across the three models. The two co-primary endpoints are the mean difference in normalized pressure risk and the mean difference in retained discharge loss. We require the pressure interval to fall inside $\pm .005$ and the discharge interval to lie above zero. Two two-sided $97.5\%$ intervals target joint coverage of at least $95\%$ asymptotically by Bonferroni. The pressure margin allows half a percent of the unconditional mean pressure error. With the predictors fixed, the interval also fits half that margin. This inference conditions on the three predictors and the calibration choices. It does not establish equivalence for each seed separately.

The fixed-model intervals are $[-0.00174,0.00191]$ for pressure and $[0.132,0.157]$ pp for discharge. The selected difference of $0.144$ pp is five to seven times the median magnitude in Table~\ref{tab:outlet_seeds}. It measures how far a deliberately selected pair transfers, rather than the expected cost of an arbitrary change of basis.

\paragraph{Sensitivity to model sampling.}
Each of 4,000 crossed bootstrap draws resamples test fields once for all predictors and model indices separately, with replacement at the original sample sizes. We rebuild both queues per sampled model and average paired gaps. Refitting, calibration and basis selection remain fixed. Three Darcy and five EM models limit inference about retraining.

The Darcy $97.5\%$ intervals are $[-.00288,.00324]$ for $R_B-R_A$ and $[.102,.200]$ pp for discharge. This pressure interval fits $\pm .005$ but exceeds $\pm .0025$. In the three-input comparison at 1,000 labels (Appendix~\ref{app:label_budget}), adding entropy gives $95\%$ intervals for $\Delta R$ of $[-.00053,.00090]$ on EM and $[-.00666,.00269]$ on Darcy. Severe misses change by $0.00$ pp $[-.68,1.91]$ and $-1.00$ pp $[-7.41,4.40]$, respectively, using each model's calibration 90th percentile. These intervals allow both better and worse tail protection.

\paragraph{Where the loss comes from.}
For $m$ swaps among $n-b$ retained cases, the retained loss difference is $m/(n-b)$ times the difference of mean losses in the two exclusive sets. For discharge, pooling the three equally sized tests gives $5{,}477(3.396-2.132)/48{,}000=0.144$ pp up to rounding. The corresponding pressure gap is small because the two exclusive pressure means nearly coincide. The native basis gives mean retained discharge error $2.724\%$, between A and B. The targeted pairs are unusual even among pressure matches (Table~\ref{tab:outlet_seeds}).

\paragraph{Changing the action.}
Keeping the flagged fifth fixed, two Jacobi sweeps with damping $2/3$ from the network prediction remove $.267$ and $.221$ pp of whole-batch discharge loss for A and B, respectively. Pressure gains are $.0317$ and $.0334$ pp. For the time-limited comparison, we time one direct sparse solve per assembled system on one CPU worker, round each charge up to $.1$ ms, and use one fifth of all ticks rounded down. We apply identical charges to both policies, ordered by score, with no skipping. The two prefixes average 4,005.7 and 4,001.7 solves per model. A separate exact knapsack for each loss gives mean pressure regrets $.0616$ and $.0619$ pp. The larger difference in discharge regret appears in Table~\ref{tab:outlet}. The score vectors are supplied, and the timings exclude GPU inference, assembly and online queue overhead. The clock and partial-correction comparisons are secondary.

\paragraph{Sensitivity to the fraction verified.}
Table~\ref{tab:outlet_sweep} moves only the cutoff. Only the original 20\% test used the planned joint rule. Other comparisons are exploratory, without multiplicity correction.

\begin{table}[!htbp]
\centering
\caption{\textbf{Fixed policies across verification budgets.} Pressure and discharge compare retained errors (B minus A). Jacobi compares whole-batch discharge error removed (A minus B). Brackets give pointwise 95\% intervals from 2,000 shared-field bootstrap draws. We resample 20,000 inputs, recompute the two prefixes per model and average over the three FNOs.}
\label{tab:outlet_sweep}
\small
\begin{tabular*}{\linewidth}{@{\extracolsep{\fill}}rrrrr@{}}
\toprule
Checked (\%) & Changed (\%) & $10^3\Delta R$ & Discharge (pp) & Jacobi gain (pp) \\
\midrule
5 & 6.92 & $3.83\,[2.77,4.91]$ & $.082\,[.075,.089]$ & $.0251\,[.0227,.0276]$ \\
10 & 11.53 & $2.61\,[1.37,3.84]$ & $.109\,[.100,.117]$ & $.0355\,[.0324,.0387]$ \\
15 & 15.28 & $1.61\,[0.21,3.02]$ & $.124\,[.115,.135]$ & $.0408\,[.0376,.0445]$ \\
20 & 18.26 & $0.15\,[-1.40,1.65]$ & $.144\,[.134,.155]$ & $.0466\,[.0430,.0503]$ \\
25 & 20.55 & $-0.48\,[-2.19,1.19]$ & $.141\,[.130,.153]$ & $.0442\,[.0406,.0482]$ \\
30 & 22.49 & $-1.88\,[-3.70,0.02]$ & $.131\,[.118,.144]$ & $.0382\,[.0343,.0424]$ \\
40 & 24.29 & $-2.87\,[-5.10,-0.79]$ & $.086\,[.072,.101]$ & $.0216\,[.0174,.0259]$ \\
50 & 24.49 & $-2.62\,[-5.19,-0.49]$ & $.023\,[.005,.040]$ & $.0041\,[-.0002,.0081]$ \\
\bottomrule
\end{tabular*}
\end{table}

\section{Which signals survive a matched comparison?}
\label{app:evaluation_audit}
The Darcy experiments reuse the fields and frozen predictors of Appendix~\ref{app:fno}. We vary the available labels, the input features and the scoring coordinates separately.
\subsection{Shared calibration budgets}
\label{app:label_budget}
\label{app:darcy_transfer}
We compare 15 scores on five frozen EM models (1,000 fresh fields, seed 20260923) and three Darcy FNOs (the representation study). Each task has 1,000 separate calibration cases. Twenty permutations shared across scores and predictors give nested subsets of 8 to 256 labels in powers of two. We orient each scalar to minimize error on the lowest-scoring four fifths of the calibration subset. Input ridge uses contrast, roughness and occupied area. Four-fold cross-validation selects its penalty from $\{10^{-4},10^{-2},1,100\}$ with midrank transforms fitted within folds. A common random permutation breaks ties.

We keep 800 test cases and average $R$ by trapezoidal integration over log label count. On EM, input ridge gives $.9665$ and adding entropy gives $.9667$. On Darcy the corresponding ratios are $.9395$ and $.9388$. The best scalar differs across tasks, Gini on EM ($.9648$) and input roughness on Darcy ($.9366$). The 1,000-label comparison uses one fit per predictor. Paired intervals resample test fields jointly 2,000 times with all calibration choices fixed.

A separate Darcy fit adds mean conductivity, predicted RMS and predicted roughness. Adding entropy to this fit changes $.93\%$ of decisions. Its $\Delta R$ of $+.00062$ $[-.00074,.00205]$ accompanies a severe-miss gap of $+1.16$ pp $[-.81,3.01]$. The two protocols share test cases. The supplement lists every policy, the fitting rules and the separate budget curves.

\subsection{Matching the labels used by intermediate predictors}
\label{app:heads}
For Table~\ref{tab:heads}, we refit three pointwise heads on blocks 1--3 of each of three frozen Darcy FNOs. Each head has two affine maps separated by GELU, with the backbone width and the task output dimension. Darcy uses the same boundary envelope as the final prediction. We fit the heads for 20 epochs by AdamW (step size $.003$, weight decay $.0001$, batch up to 64) on mean relative field error. The score is the spatial and component mean of the population variance across the three head outputs and the final prediction. No extra validation labels choose a probe checkpoint. The ridge and entropy policies receive the same labeled fields. Heads use the full reference field, whereas calibration of scalar scores uses its error.

The three models share 1,000 calibration and 1,000 test fields. Twenty permutations supply nested calibration subsets. At the full budget there is one fit per model. Median inference times for 64 fields on GPU are 3.66 ms without probes and 3.77 ms with probes.

\begin{table}[!htbp]
\centering
\caption{\textbf{Equal numbers of labeled Darcy fields.} Mean retained ratio at 80\% coverage. Bold marks the lowest ratio at each budget. Each probe sees the reference field. The scalar policies use only the field error.}
\label{tab:heads}
\resulttableformat
\begin{tabular*}{.91\linewidth}{@{\extracolsep{\fill}}lrrrrrrr@{}}
\toprule
Labels & 8 & 16 & 32 & 64 & 128 & 256 & 1,000\\
\midrule
Input ridge & \textbf{.9567} & \textbf{.9454} & \textbf{.9383} & \textbf{.9353} & \textbf{.9338} & \textbf{.9325} & \textbf{.9315}\\
Entropy & .9860 & .9844 & .9818 & .9789 & .9782 & .9750 & .9750\\
Layer probes & .9741 & .9745 & .9727 & .9722 & .9683 & .9647 & .9472\\
\bottomrule
\end{tabular*}
\end{table}

\paragraph{Does the comparison transfer to discharge?}
On a separate Darcy cohort we freeze three predictors and check 800 of 4,000 test fields. We fit linear heads on blocks 2 and 3 and rank by their spatially averaged variance with the final prediction. A ridge model uses seven input and output summaries to predict each loss. Both use the same nested subsets of 1,000 calibration fields in 20 random orders. The heads see pressure fields and ridge sees scalar losses. At eight labels the heads recover $1.05$ pp less pressure loss but $1.97$ pp more discharge loss, winning on discharge in 17 of 20 orders after averaging over models. At 256 labels the discharge gap falls to $-0.68$ pp with three wins. The orders share test fields.

\subsection{Linearized predictive variance}
We compare dense and diagonal curvature approximations in the Laplace framework~\citep{daxberger2021laplace}. For Darcy, let $J_i$ be the field Jacobian in a parameter subspace and $C_i=J_i^\top J_i/1024$. Inspired by \citet{magnani2025luno}, we integrate linearized Gaussian variance as $\mathrm{tr}(C_i H^{-1})$ with $H=\sum_{\rm train} C_i+\lambda I$ and $\lambda$ set to $.001$ times the mean diagonal of the summed Gram. We use either the 32 readout weights or 32 Gaussian tangent directions across all layers scaled by each weight tensor's RMS. Forward derivatives cover all 4,096 training inputs. Rotating the basis conjugates both matrices and preserves the trace. Discarding off-diagonal precision breaks invariance. This restricted model does not reproduce the full LUNO benchmark.

\begin{table}[!htbp]
\centering
\caption{\textbf{Darcy uncertainty in two parameter spaces.} Native scores and disagreement under fixed orientation. Bold marks the better value within each pair. Dense averages eight rotations.}
\label{tab:linear}
\small
\begin{tabular}{@{}llrrrr@{}}
\toprule
Space & Precision & $\rho_s$ & $R$ & Changed at $45^\circ$ (\%) & Dense (\%)\\
\midrule
Readout & Full & \textbf{.295} & \textbf{.966} & \textbf{0} & \textbf{0}\\
        & Diagonal & .082 & .979 & 14.40 & 19.33\\
All layers & Full & \textbf{.387} & \textbf{.959} & \textbf{0} & \textbf{0}\\
           & Diagonal & .120 & .978 & 3.47 & 3.94\\
\bottomrule
\end{tabular}
\end{table}

\subsection{A dense posterior over every trainable parameter}
\label{app:dense}
Following the linearization principle of \citet{magnani2025luno}, we fit a separate reduced-basis neural operator small enough to propagate full parameter covariance. Training-only principal components map log conductivity to 20 standardized coordinates and reconstruct pressure from 32 coefficients plus the training mean. A $20$--$32$--$32$ tanh network with a linear output has 1,728 weights and biases. All participate in the posterior. The empirical bases are fixed. We fit three models on 4,096 fields for 300 epochs (AdamW, batch 256, cosine decay from $.01$, coefficient mean square loss after division by a common RMS). Errors include truncation.

Let $J_i$ be the Jacobian of the normalized coefficient prediction with respect to these parameters. For a unit Gaussian noise model on the coefficients, set
\[
 H_0=\sum_{i\in\mathrm{train}}J_i^\top J_i,\quad
 H=H_0+10^{-3}\frac{\mathrm{tr}(H_0)}{1728}I.
\]
The local Gaussian approximation has covariance $H^{-1}$. For orthonormal output modes $B$, the function covariance up to the common scale is $BJ_iH^{-1}J_i^\top B^\top$. Its trace gives our score. We check the analytic Jacobian by central differences and use double-precision Cholesky solves. This implements dense linearized inference on the stated operator, with a fixed damping rule and no claim of posterior calibration or reproduction of a published leaderboard.

We rotate pairs of standardized inputs through $45^\circ$ and apply the inverse to the first weight matrix. The induced parameter change is orthogonal, so conjugation leaves the trace invariant. On 1,000 held-out fields, the largest absolute prediction change is below $3\times10^{-17}$ and the largest relative variance change is below $1.6\times10^{-14}$. The mean prediction error is $1.77\%$. Dense scores yield $\rho_s=.532$ and $R=.9514$. Using only the precision diagonal gives $.555$ and $.9486$. Neither queue changes at 80\% coverage. Thus diagonalization permits sensitivity, as in Table~\ref{tab:linear}, but need not cause a single exchange.

\subsection{How much can a coordinate change move the cutoff?}
\label{app:shear}
Replacing features $z$ by $Az$ and decoding with $D\circ A^{-1}$ preserves every prediction for invertible $A$. Two selections of size $k$ among $n$ cases can disagree on at most $2\min(k,n-k)/n$ of the cases. The bound follows by counting entries and exits.

\CubeInlineEvidence{%
\textbf{Score order depends on coordinates.}\enspace Consider a unit vector $z(\theta)=(\cos\theta,\sin\theta)$, absolute component magnitudes, and a median threshold. Entropy strictly increases as the two magnitudes become closer. On three inputs $a,b,c$ at $0^\circ$, $15^\circ$, and $45^\circ$, the entropy order is $a<b<c$ (Figure~\ref{fig:icml_rotation}). Rotate the internal coordinates by $30^\circ$ and undo the rotation in the decoder. All predictions, errors, and vector norms are identical. The entropy order is now $c<a<b$. Reversing the score cannot recover the original order. The construction applies at every $T>0$. 
}{%
\includegraphics[width=\linewidth]{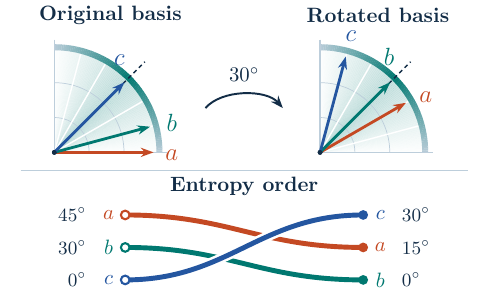}
\captionof{figure}{\textbf{Rotation changes the entropy ordering.} Entropy rises toward the dashed diagonal. Paths track each vector from its original rank to its new rank, low to high from top to bottom. Angles give the distance to the diagonal. Inverse decoding preserves predictions.}
\label{fig:icml_rotation}
}

\paragraph{A sharp example with nearly parallel features.}
Choose distinct unit vectors at angles $0<\theta<\delta<\pi/4$. Their pairwise cosines approach one as $\delta$ shrinks. For magnitudes $a\ge b$ and interpolated quantile $b+q(a-b)$, $0<q<1$, the absolute gate margins are $(1-q)(a-b)$ and $q(a-b)$. Both entropies increase with $\theta$ at any positive temperature. A common $\pi/4$ rotation changes the gap from $\cos\theta-\sin\theta$ to $\sqrt{2}\sin\theta$, reversing the order. The $L_1$ norm likewise switches from $\cos\theta+\sin\theta$ to $\sqrt{2}\cos\theta$. The two lowest-$k$ sets occupy opposite ends, attaining the bound. For equal-length orthogonal inputs in $d\ge 2n$, even arbitrary strict orders of $L_1$ scores are possible. Assign each input its own coordinate plane and angle, then extend the two normalized systems to orthonormal bases.

\paragraph{Bounding displacement on trained features.}
Partition $[-\pi/4,\pi/4]$ into 2,048 intervals of radius $r$ for a shared rotation of channel pairs. For a pair $P$ with $m$ sites, the reverse triangle inequality bounds the change in channel RMS from the center by $r\|P\|_2/\sqrt m$. For energy bounds $l,u$, monotonicity of the quantile $Q$ encloses centered energies in $[l-Q(u),u-Q(l)]$. Entropy decreases with absolute margin. Average its extrema, reversing endpoints for negative orientation. Within each interval, give original insiders their lower scores and outsiders their upper scores, favoring outsiders at ties. No admissible top-$k$ ranking can admit more outsiders. Twice the maximum entry count divided by $n$ thus bounds displacement above. The largest observed center displacement bounds it below. As an invariant control, normalized Gram-spectrum entropy yields $\rho_s=.217$, $R=.973$.

\paragraph{Beyond rotations.}
Let $Z_i$ have $d$ rows and $m$ sites. For any invertible path $A(t)$ compensate the decoder by $A(t)^{-1}$. For row $a_j(t)^\top$ moving at speed at most $L_j$, its RMS energy changes over an interval of radius $r$ by at most $r L_j\|Z_i\|_2/\sqrt m$ from its midpoint, by the reverse triangle inequality (matrix spectral norm). Applying the quantile and entropy enclosures of the finite-cover argument above gives the same queue bounds. For the common shear $(x,y)\mapsto(x+ty,y)$ on every pair, the sharper radii are $r\,\mathrm{RMS}(y)$ and zero. We use 1,024 intervals on $[-1,1]$ and a fixed calibration sign. For the three rerun Darcy FNOs ($d=32$, $n=1,000$), the maxima lie in $[8.8,9.4]$, $[25.8,26.4]$ and $[34.6,35.0]\%$ in double precision, without directed rounding.

\paragraph{What survives any invertible map?}
Let $G_i=Z_iZ_i^\top/m$ and $C$ be the positive definite calibration mean of $G_i$. For nonzero fields take the entropy of the normalized generalized eigenvalues of $(G_i,C)$. Congruence multiplies $\det(G_i-\lambda C)$ by $\det(A)^2$, leaving every root unchanged. At $t=1$ no decisions change and the largest score difference is below $9\times10^{-15}$. Yet signed rank correlations with error are just $.045$, $.010$ and $.085$. Invariance alone cannot select a useful score.

\subsection{Why Haar screening improves on db2 in Darcy flow}
\label{app:band}
Haar responds to first differences, whereas db2 annihilates affine signals away from boundaries. For an axis-aligned sinusoid, write $s=\sin(\omega/2)$. The squared high-pass responses divided by two are $s^2$ and $s^4(3-2s^2)$, respectively, by expansion of the filters. The extra zero suppresses smooth gradients. Darcy pressure vanishes at the boundary, but its normal derivative carries flux. The periodic extension of a nonperiodic hidden map can also introduce a seam. These mechanisms predict sensitivity to both frequency content and where a filter samples it.

For Table~\ref{tab:band}, we repeat the crossed Darcy training protocol with seeds 0 and 1 under each training basis. Each test changes only the block inputs seen by the scorer. The predictor, true errors and test identities stay fixed. We refit the original neutral temperature and score orientation on the 500 calibration fields per intervention. We separate frequencies by a circular Fourier cutoff of four cycles per domain and keep either side at every block. A spatial control removes one outer ring of detail cells at each scale. A phase control reverses the db2 filters on both axes, preserving their magnitude response. To check support length we also use a four-tap orthonormal intermediate filter. Its low-pass coefficients are
\[
 (1,1,1,1)/\sqrt{8}+
 (\sin t,\cos t,-\sin t,-\cos t)/2
\]
with $t=-75^\circ$, halfway between padded Haar ($-45^\circ$) and db2 ($-105^\circ$).

\begin{table}[!htbp]
\centering
\caption{\textbf{Frequency and boundary interventions on frozen features.} Mean retained ratios over two seeds for each training basis. Bold marks the better readout within a row and training basis.}
\label{tab:band}
\small
\begin{tabular*}{.96\linewidth}{@{\extracolsep{\fill}}lrrrr@{}}
\toprule
& \multicolumn{2}{c}{Haar training} & \multicolumn{2}{c}{db2 training}\\
\cmidrule(lr){2-3}\cmidrule(l){4-5}
Features & Haar & db2 & Haar & db2\\
\midrule
All & \textbf{.9560} & .9926 & \textbf{.9680} & 1.0006\\
Interior & \textbf{.9564} & .9715 & .9769 & \textbf{.9667}\\
Low only & \textbf{.9729} & .9750 & .9841 & \textbf{.9799}\\
High only & .9945 & \textbf{.9895} & \textbf{.9836} & .9881\\
\bottomrule
\end{tabular*}
\end{table}

Across the four models the db2 minus Haar gap falls from $.03466$ to $-.00027$ after low frequencies are removed. The change is $.03493$ $[.02539,.04570]$ from 2,000 paired draws of the same 1,000 test fields. Removing the outer ring reduces the mean gap to $.00242$. The intermediate and reversed filters yield $R=.9862$ and $.9866$, between Haar ($.9620$) and db2 ($.9966$). Neither band alone recovers Haar's advantage. The full spatial arrangement of smooth variation and fine detail matters to the nonlinear gate. The result identifies a dependence of screening on boundary cells and frequency mixing. It does not identify physical flux as the unique cause, since masking a ring also changes the threshold sample.

\paragraph{Holding the threshold fixed.}
A separate intervention freezes three Darcy FNOs and compares Haar and db2 on their feature fields. We score one level of detail coefficients on a $16^2$ grid, orient on 1,000 cases and measure $R$ on 4,000 fresh fields. The db2 minus Haar gap is $-.00248$ over the full grid. Removing the outer ring while retaining each original 85th percentile gives $+.00367$. Recomputing the percentile gives $-.00347$. Thus the apparent boundary effect depends on how masking changes the gate. The direction does not transfer uniformly across predictors.

\paragraph{Smoothing the same coefficient fields.}
We blur the log conductivities of 1,000 calibration and 2,000 test cases by Gaussian kernels of width $0,.75,1.5,3$ grid spacings. We solve each modified problem again and recalibrate directions. The RMS nearest-neighbor variation falls from $.153$ to $.093$. For outlet loss the db2 minus Haar gap in $R$ falls from $.0252$ to $.0200$, $.0008$ and $.0020$. At the same time field error rises from $.91\%$ to $2.74\%$. Smoothing changes both the medium and the predictor's error distribution.

\section{Physical targets and forecast horizons}
\label{app:physics_controls}
\subsection{A nonlinear evolution equation}
\label{app:vort}
\paragraph{An accurate, single-pass predictor.}
On the periodic square $[0,2\pi)^2$ we solve the unforced vorticity equation
$\partial_t w+A(w)=\nu\Delta w$, with $A(w)=\nabla^\perp(-\Delta)^{-1}w\cdot\nabla w$ and $\nu=.003$.
We draw independent Gaussian fields on a $32^2$ grid, remove the constant, multiply Fourier modes by $\exp(-|k|^2/28)$, keep $\|k\|_\infty\le10$, and normalize each field to unit RMS. We project the nonlinear product back onto these modes. Each interval $h=.12$ uses 16 fourth-order Runge--Kutta steps in double precision. Doubling this count changes the first target by at most $6.7\times10^{-9}$ in relative norm on the last 64 cases. This checks time integration on the stated grid.

Three four-block FNOs (width 32, ten modes per axis) predict the increment from the current vorticity. Each uses 4,096 training fields, 32 epochs, batch 64 and AdamW with cosine decay from $.003$. Another 1,000 fields orient scores and set the severe threshold for each horizon. All predictors share 1,000 test fields. We rotate adjacent channels by $45^\circ$ before the final convolution and compensate in its weights. The first forecast changes by at most $5.4\times10^{-7}$ pointwise. Its entropy queue changes on $26.73\%$ of fields $[25.47,28.00]$, yet $\Delta R=.00268$ $[-.00179,.00644]$. Here and below, paired 95\% intervals use 2,000 draws of shared fields and rebuild queues at fixed calibration.

\paragraph{Testing the dynamics directly.}
For a predicted step $w\mapsto p$ we compute
\[
 D_h=\frac{\|(I-h\nu\Delta/2)^{-1}
 [p-w+\tfrac h2(A(w)+A(p)-\nu\Delta(w+p))]\|_2}{\|w\|_2}.
\]
The Fourier multiplier removes the implicit diffusion factor. If $p_*$ solves the projected trapezoid equation and $A$ is $L$-Lipschitz along the segment from $p_*$ to $p$, then
\[
 |D_h\|w\|_2-\|p-p_*\|_2|\le hL\|p-p_*\|_2/2.
\]
Indeed, subtract the vanishing residual at $p_*$ and use the reverse triangle inequality and the inverse multiplier's norm of one. This compares two discrete states. Time truncation and accumulated forecast errors remain. We therefore test the running mean of $D_h$ up to the target step against initial entropy and the relative change from the initial field. The latter needs no equation. At step eight the defect still improves $R$ over this control by $.0201$ $[.0166,.0235]$.

\begin{table}[!htbp]
\centering
\caption{\textbf{Screening nonlinear forecasts.} Mean over three models at 80\% coverage. Change compares the forecast with the initial state. Miss is the fraction of severe fields retained by defect screening.}
\label{tab:vort}
\small
\begin{tabular*}{.96\linewidth}{@{\extracolsep{\fill}}rrrrrrr@{}}
\toprule
& & \multicolumn{3}{c}{Retained $R\downarrow$} & \multicolumn{2}{c}{Defect}\\
\cmidrule(lr){3-5}\cmidrule(l){6-7}
Step & Error (\%) & Entropy & Change & Defect & $\rho_s$ & Miss (\%)\\
\midrule
1 & .688 & .9822 & .9522 & \textbf{.9271} & .988 & 0.00\\
2 & 1.329 & .9836 & .9574 & \textbf{.9335} & .980 & .55\\
4 & 2.647 & .9865 & .9674 & \textbf{.9476} & .948 & 1.21\\
8 & 6.144 & .9885 & .9779 & \textbf{.9578} & .905 & 5.45\\
\bottomrule
\end{tabular*}
\end{table}

\begin{figure}[!htbp]
\centering
\includegraphics[width=.98\linewidth]{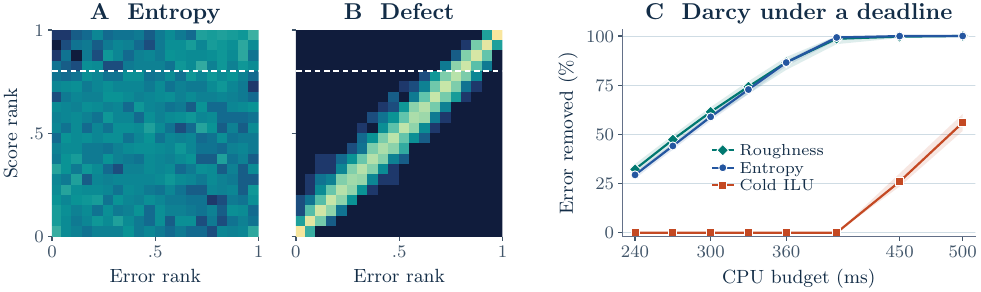}
\caption{\textbf{What can a verifier afford to measure?} A--B show one-step vorticity ranks within each model. Brighter cells contain more cases on a shared $\log(1+\mathrm{count})$ scale, from zero to 150. Cases above the dashed line receive checks. C shows the fraction of Darcy pressure error removed by the deadline. Bands span three passes over the same batches. The cold policy builds a new incomplete factorization for each field.}
\label{fig:mechanisms}
\end{figure}

For the one-step comparison in Table~\ref{tab:vort} and Figure~\ref{fig:mechanisms}, the median over models for 64 cases is 3.73 ms for the GPU predictor, 1.84 ms for the extra defect and 37.16 ms for the reference step (eight warm-ups and 30 synchronized repeats per model). These are shared-device timings for short, smooth flows. In particular, the zero observed miss rate at step one gives no guarantee for turbulent long rollouts.

\subsection{Paired forecasts at two resolutions}
\label{app:flows_new}
For the independent study in Table~\ref{tab:flow_scores}, we repeat the periodic experiment with 4,096 training, 512 validation, 1,000 calibration and 2,000 test fields per grid. On $64^2$ we replace 28 in the spectral envelope by 48, increase the cutoff to 21 and take 32 RK4 substeps. Step doubling on 64 examples changes the first target by at most $4.16\times10^{-9}$ on $32^2$ and $3.19\times10^{-10}$ on $64^2$. The grid comparison also changes the input spectrum and model bandwidth. Each FNO uses four width-32 blocks with 10 or 16 modes, AdamW, batch 64 and 32 epochs with cosine decay from $.003$. Validation selects the checkpoint. Five standard and five dropout models train independently per grid. Each dropout network supplies 20 channel-mask draws at rate $.05$ before the final projection. We average their within-network variances for one-step scoring.

With $F$ the vorticity right-hand side, we measure the relative norm of $w_{t+1}-w_t-\frac{h}{2}(F(w_t)+F(w_{t+1}))$ after dividing each Fourier coefficient by $1+h\nu |k|^2/2$, relative to $\|w_t\|_2$. Kinetic energy weights nonzero spectral power by $|k|^{-2}$ and enstrophy sums all power. Common factors cancel in relative errors. The paired intervals in Figure~\ref{fig:target_reversal} condition on the five predictors.

\paragraph{Equal numbers of labeled fields.}
We use the same nested calibration prefixes of 8, 16, 32, 64, 128, 256 and 1,000 cases. Target-specific ridge regression uses initial and predicted Laplacian norms, forecast increment norm, maximum predicted magnitude and the norm of the squared input. The entropy feature thresholds channel RMS values at their 85th percentile with temperature $.2$. The probe fits the full increment from block two and ranks by squared disagreement with the model. We match label counts while the probe receives richer spatial supervision.

\paragraph{Calibration subsampling and the tail.}
We repeat the prefix comparison with 20 permutations of the same calibration pool shared by the five models. At 8, 16 and 1,000 labels, mean $64^2$ field gains are $24.33$, $24.90$ and $25.31\%$ for ridge versus $24.83$, $24.85$ and $24.88\%$ for the probe. With entropy they are $24.14$, $24.75$ and $25.38\%$ for ridge. At $32^2$, ridge and probe go from $23.21$ versus $23.55\%$ to $24.08$ versus $23.60\%$. Test cases remain fixed. For each model we separately identify the 20 largest step-eight test errors. The worst-percentile statistic divides their uncorrected loss after checking 400 cases by their original loss. Field regret relative to checking the worst 400 on $64^2$ is $.65$ pp for defect versus $1.88$ pp for spread. The severe-case counts missed average 49.2 and 116.4 out of 219.6, using the 90th percentile of all 1,000 calibration errors.

\paragraph{Last-layer coordinates.}
For spatial feature Gram $G$ and training sum $H$ regularized by $10^{-4}$ times its mean diagonal, the variance score is $\operatorname{tr}(GH^{-1})$. We transform both matrices by congruence, including regularization, and compensate the final weights by the inverse change of basis. With dense precision no decision changes. With diagonal precision a rotation changes $5.46\%$ and $5.90\%$ on the two grids. Scaling channels from $.5$ to 2 before rotation raises these fractions to $7.56\%$ and $6.44\%$.

\subsection{All-parameter linearization on a phase field}
\label{app:phase3d}
On a periodic $32^3$ grid we evolve $u_t=.02\Delta u+u-u^3$ to time $.2$. We smooth Gaussian inputs with $\exp(-|k|^2/24)$, normalize to unit RMS and apply $\tanh$. The reference alternates exact spectral diffusion half-steps with exact pointwise reaction. Each learned layer combines $v$ and $v^3$ after applying each of four heat kernels $\exp(-.02s|k|^2)$ for $s\in\{0,.07,.16,.30\}$. All 16 weights of the two layers are fitted by damped Gauss--Newton on 1,024 fields over 24 iterations with checkpoint selection on 128 validation fields. For the Jacobian $J$ of the entire field, the mean training $J^\top J$ per voxel plus $10^{-6}I$ defines the precision. We compare the trace of the propagated covariance per voxel before and after rotating all 16 parameter axes. The FNO calculation above covers only its last layer.

In Table~\ref{tab:phase_new}, free energy averages $.01|\nabla u|^2+(1-u^2)^2/4$. The three predictors have mean relative field and absolute relative free-energy errors of $.1040\%$ and $.00226\%$. A single Strang step gives $.0563\%$ and $.00881\%$. Median GPU times for batches of 32 are 1.55 ms for prediction, 3.63 ms including dense scoring, .28 ms for one split step and 7.60 ms for the reference. We use 20 synchronized repetitions after three warmups with inputs resident on the device.

\begin{table}[!htbp]\centering\caption{Each method checks 200 of 1,000 test fields per model. All six scores act on the same predictions. The reference uses 32 Strang steps. Doubling that count changes relative field values by at most $4.44\times10^{-7}$ on the first 64 inputs.}\label{tab:phase_new}\resulttableformat
\begin{tabular*}{.92\linewidth}{@{\extracolsep{\fill}}lrr@{}}
\toprule
Verification score&Field loss removed (\%)&Free-energy loss removed (\%)\\\midrule
Full parameter variance &19.98&15.43\\
Diagonal precision &20.00&22.55\\
Rotated diagonal precision &20.12&25.72\\
Ensemble spread &19.99&15.45\\
Initial free energy &19.83&13.88\\
Disagreement with one split step &\textbf{20.48}&\textbf{27.55}\\\bottomrule
\end{tabular*}\end{table}

\paragraph{Propagating variance through the target.}
For output $u$, let $a$ be the gradient of the scalar target with respect to its spatial samples. The relative variance score is $a^\top JH^{-1}J^\top a/Q(u)^2$. For free energy $Q$, the gradient is $(-.02\Delta u+u^3-u)/N^3$. We freeze the $32^3$ weights and training precision, then generate 1,000 new inputs on $32^3$ and 500 on $64^3$ using the same spectral law. At each resolution we replace the highest-scored fifth. The linearized field score and target score share dense precision. The diagonal rows discard the off-diagonal entries of precision before inversion. Free energy benefits from target propagation on both grids with dense precision, while the diagonal approximation reverses that comparison. The same construction offers little benefit for the flow models. On $64^2$ the last-layer score captures $23.19\%$ of energy loss by field variance and $22.98\%$ by relative energy variance.
\begin{table}[!htbp]
\centering
\caption{\textbf{Free-energy loss removed on independent phase fields (\%).} Each column averages three frozen models. Field and target columns refer to the score being ranked. The numerical gap uses disagreement with a single Strang step. Bold marks the best mean at each resolution.}
\label{tab:phase_transfer}
\resulttableformat
\begin{tabular*}{.9\linewidth}{@{\extracolsep{\fill}}lrrrr@{}}
\toprule
&\multicolumn{2}{c}{$32^3$ (200 checks)}&\multicolumn{2}{c}{$64^3$ (100 checks)}\\
\cmidrule(lr){2-3}\cmidrule(lr){4-5}
Score&Field&Target&Field&Target\\\midrule
Dense precision &14.68&26.19&13.17&\textbf{25.55}\\
Diagonal precision &20.79&12.93&21.59&11.49\\
Ensemble spread &14.49&---&12.57&---\\
Numerical gap &\textbf{27.39}&---&23.97&---\\\bottomrule
\end{tabular*}
\end{table}

\subsection{A public wave checkpoint under frequency shift}
\label{app:external}
We evaluate the public \texttt{UNetClassic-helmholtz\_staircase} weights from The Well on complex pressure at $1024\times256$. Each frequency file contains three sequences. We partition each into ten disjoint windows, predicting the fifth frame from four normalized frames and the static mask. We rotate the 48 channels before the last projection by $45^\circ$ and counter-rotate its weights (maximum change below $1.4\times10^{-6}$). We orient scores and set the severe cutoff ($1.779\%$) on files 006, 04, 08 and 11. File identifiers follow the public test archive. We reserve 02, 06, 09 and 13 for initial evaluation and use 15, 17, 18, 20, 21, 23, 24 and 25 for a subsequent check without refitting. Persistence gives $12.81\%$ mean error. These are descriptive comparisons on correlated windows, with only four and eight test frequencies.

\begin{table}[!htbp]
\centering
\caption{\textbf{A fixed policy under frequency shift.} Bold marks lower loss within a cohort. Regret is the gap to exact replacement of the highest-error fifth in pp of mean relative error.}
\label{tab:external_shift}
\small
\begin{tabular}{@{}llrrrrr@{}}
\toprule
Cohort & Score & $\rho_s$ & $R$ & Missed / severe & Tail left (\%) & Regret (pp)\\
\midrule
First 120 & Native & .193 & 1.009 & 12/19 & 63.14 & .131\\
          & Rotated & \textbf{.785} & \textbf{.896} & \textbf{5/19} & \textbf{26.17} & \textbf{.013}\\
Next 240 & Native & \textbf{.765} & \textbf{.918} & 154/202 & \textbf{70.12} & \textbf{.013}\\
         & Rotated & .308 & .946 & 154/202 & 72.70 & .067\\
\bottomrule
\end{tabular}
\end{table}

Allocating six slots per frequency lowers disagreement to $15.0\%$ and $12.5\%$. Within-frequency $\Delta R$ averages $-0.0014$ and $+0.0097$, versus $-0.1132$ and $+0.0287$ pooled. The initial gain largely came from reallocating checks across frequencies. A separate public FNO run gave $99.95\%$ error on the initial cohort. We exclude this failed reproduction from claims about accurate operators.

The severe misses in Table~\ref{tab:external_shift} have a score-independent lower bound. With $s_j$ severe cases in group $j$ and quotas $b_j$, at least $\sum_j(s_j-b_j)_+$ remain. Under a pooled budget the bound falls to $(\sum_j s_j-\sum_j b_j)_+$. All 19 initial severe errors occur at one frequency, giving floors of 13 and zero, respectively. In the extension there are 202 severe cases and only 48 checks. Both pooled policies attain the floor of 154, yet leave different amounts of severe error. Counting misses alone cannot distinguish them.

\subsection{A target reversal in high-accuracy dielectric propagation}
\label{app:pulse}
\begin{figure}[!htbp]
\centering
\includegraphics[width=.98\linewidth]{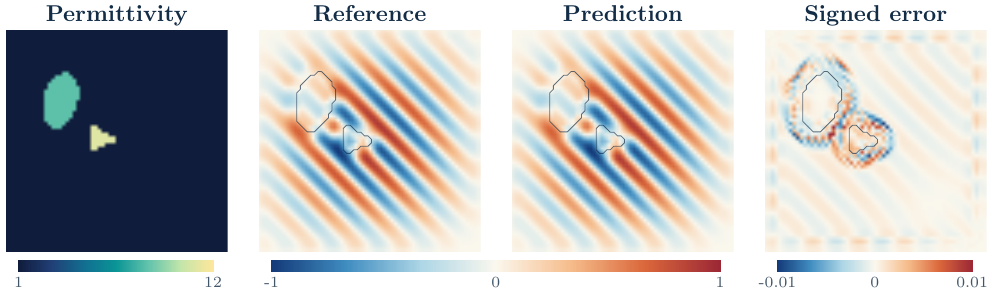}
\caption{\textbf{A dielectric wave at the lower median test error.} The reference and prediction share a field scale. The final map magnifies their signed difference on a separate symmetric scale. Contours outline the inclusions. This example is selected from the 4,000 mixed geometries by total-field error.}
\label{fig:pulse}
\end{figure}

Figure~\ref{fig:pulse} shows the dielectric pulse used to compare two losses on the same predictions in Table~\ref{tab:pulse}. The total field includes the incident wave. To isolate scattering we subtract each model's homogeneous-medium solution, applying the same subtraction to the reference. The scores and the selected cases stay fixed when we switch targets.

\paragraph{Initial-value problem.}
On the $64^2$ grid we solve $\epsilon u_{tt}=\Delta u$ with zero boundary values and zero initial velocity. Initial displacement is
\[
 \sin(\pi x)\sin(\pi y)\cos\!\left(k(x\cos\theta+y\sin\theta)+\phi\right).
\]
We draw $k\sim U[35,45]$, $\theta\sim U[-\pi/4,\pi/4]$ and $\phi\sim U[0,2\pi]$ independently. The permittivity generator places random disks and rectangles with values in $[2,12]$ against background one. The target time is five grid spacings at unit speed. The centered reference uses 80 equal time steps with a second-order start. Doubling the count changes total fields by at most $.0167\%$ on the first 64 test cases. This experiment preserves dielectric contrast and varies geometry and incident wavenumber. It evaluates short-time propagation with reflecting boundaries. It does not solve the original driven, absorbing-boundary Helmholtz problem.

\paragraph{Learning one map to the target time.}
Let $L$ denote the unscaled five-point Laplacian and $K=I+\operatorname{diag}(1/\epsilon)L/4$. We predict $\sum_{j=0}^{d-1}c_j T_j(K)u(0)$, where $T_j$ denotes a Chebyshev polynomial. This is a fitted polynomial operator with the material stencil supplied explicitly. A common coefficient vector minimizes squared spatial error on 512 training fields. We choose the first even width from 6 through 14 below 3\% mean validation error on 256 fields. Widths six and eight give $5.37\%$ and $.438\%$. Evaluation uses seven spatial stencil applications without marching the field in time. We scale channels by their training RMS and compensate in the readout. The entropy rule uses the 85th percentile and $T=.2$. On 1,000 calibration fields the native sign is positive. Rotating consecutive pairs by $45^\circ$ with inverse decoding changes the prediction by at most $3.0\times10^{-15}$ pointwise on the original test.

\begin{table}[!htbp]
\centering
\caption{\textbf{One rotation, two physical targets.} Errors and changed decisions are percentages. $\Delta R$ is rotated minus native, normalized separately by each target's mean error. Brackets give paired pointwise 95\% intervals from 2,000 field draws. Negative gaps favor rotation.}
\label{tab:pulse}
\small
\begin{tabular*}{.98\linewidth}{@{\extracolsep{\fill}}llrrr@{}}
\toprule
Test set & Target & Error (\%) & Changed (\%) & $10^3\Delta R$\\
\midrule
Original (1,000) & Total & .420 & 10.20 & $-17.64\ [-23.78,-11.67]$\\
& Scattered & .685 & 10.20 & $4.36\ [-2.01,13.66]$\\
Mixed (4,000) & Total & .425 & 7.55 & $-11.98\ [-15.61,-9.86]$\\
& Scattered & .808 & 7.55 & $3.21\ [.55,5.14]$\\
\bottomrule
\end{tabular*}
\end{table}

The homogeneous-medium prediction alone has $65.96\%$ mean relative error on the original test. The extension adds ellipses, triangles, L shapes, stars and polygons to the generator and uses 160 reference steps. We freeze the coefficients, scaling, rotation and sign. On the extension the rotation lowers normalized retained total error and raises normalized retained scattering error. Since the reference resolution in time also changes, we interpret the within-cohort comparisons only.

\subsection{Continuing the dielectric contrast}
We scale the dielectric contrast by $\alpha$ as $\epsilon_\alpha=1+\alpha(\epsilon-1)$. The source, background, grid, damping, geometry, and wavenumber stay fixed within each comparison. The resulting system is $A_\alpha u_\alpha=b$ with $A_\alpha=A_0+\alpha V$. Reference fields use complex128 block elimination, with residuals below $7\times10^{-14}$ on the four data splits. We use 21 evenly spaced wavenumbers between 35 and 45 with independent geometry counts of 2,048/256/256/512 for training, validation, calibration, and test. Both learned predictors have the same Fourier architecture and receive the same inputs. One predicts the total field directly. The other predicts the scattering response per unit contrast and adds it, scaled by $\alpha$, to a pretabulated incident field. The error for the scattered component uses $\|u_\alpha-u_0\|_2$ in its denominator.

We also train a polarization-input predictor on the smaller range $\alpha\in[0.005,0.02]$. It receives the tabulated incident field, its product with the unscaled material contrast, and a learned frequency embedding. Each of three models uses independent training initialization. It still evaluates one learned forward pass without a geometry-specific solve. At the lowest test strength its mean total-field error is $0.0083$ and scattered-field error is $0.128$. At $\alpha=0.02$ the corresponding values are $0.0375$ and $0.143$. The low-contrast specialization has a different training range from the predictor trained across the four main contrasts. The smallest total-field error therefore combines an accurate known incident field and a measurable scattered-field prediction error.

\paragraph{Normalize the residual for the requested field.}
Let $w=u_\alpha-u_0$. It solves $A_\alpha w=-\alpha Vu_0$. For an exact incident field, total-field and scattered-field residuals have the same numerator. For invertible discrete $A$ and nonzero $b$, $\|u-\hat u\|_2/\|u\|_2 \le \kappa_2(A)\|b-A\hat u\|_2/\|b\|_2$ for whole-grid norms. The condition number varies across cases, and the bound gives no ranking guarantee for the cropped errors. Alternately, $w-\hat w=A_\alpha^{-1}r$ gives $\|w-\hat w\|_2/\|\hat w\|_2 \le \|A_\alpha^{-1}\|_2\|r\|_2/\|\hat w\|_2$ for nonzero $\hat w$. This compares the residual against the amplitude of the predicted scattered signal.

Table~\ref{tab:physics_residual_normalization} compares both normalizations on the same fields. For scattered-field error, the residual divided by the predicted scattered norm gives $\rho_s=0.795$ at $\alpha=0.005$, compared with $0.433$ for entropy. It also reduces the retained/full error ratio from $0.927$ to $0.875$. Across the three training strengths, its scattered-error $\rho_s$ remains between $0.695$ and $0.795$. The ordinary source-normalized residual ranks total-field error best. The scattering-source denominator performs worse in this comparison, so the ranking benefit depends on which observable sets the scale.

\begin{table}[!htbp]
\centering
\caption{\textbf{Screening the same weak-scattering prediction.} Results at $\alpha=0.005$ average three models over 384 independent geometries. The calibration labels and 80\% coverage are shared. Residuals use the same numerator. Bold compares the four scores separately for each target and endpoint.}
\label{tab:physics_residual_normalization}
\resulttableformat
\begin{tabular*}{\textwidth}{@{\extracolsep{\fill}}lrrrr@{}}
\toprule
& \multicolumn{2}{c}{Total-field error} & \multicolumn{2}{c}{Scattered-field error} \\
\cmidrule(lr){2-3}\cmidrule(lr){4-5}
Score & $\rho_s\uparrow$ & Retained/full $\downarrow$ & $\rho_s\uparrow$ & Retained/full $\downarrow$ \\
\midrule
Allocation entropy & $0.536$ & $0.894$ & $0.433$ & $0.927$ \\
Residual / total source & $\mathbf{0.891}$ & $\mathbf{0.807}$ & $0.258$ & $0.928$ \\
Residual / scattering source & $0.306$ & $0.977$ & $0.062$ & $0.975$ \\
Residual / predicted scattered field & $0.464$ & $0.919$ & $\mathbf{0.795}$ & $\mathbf{0.875}$ \\
\bottomrule
\end{tabular*}
\end{table}

\paragraph{What the exterior residual cannot see.}
At full contrast, write $A=A_0+V$ with $V$ supported inside the material. A Green decoder turns an estimated internal field $v$ into $\hat u=u_0-A_0^{-1}Vv$, where $A_0u_0=b$. Thus $b-A\hat u=V(v-\hat u)$. The residual vanishes in the exterior for every $v$, including ones that give the wrong radiated field. A small exterior residual is consequently insufficient evidence of a small global error.

\paragraph{Amplitude and phase.}
\label{app:independent_checks}
We use the official Maxwell-3D shards from PDEArena, with 300 training trajectories and 75 test trajectories. We partition the validation trajectories into 38 for checkpoint selection and 37 for score calibration. Both configurations forecast from the second frame of each test trajectory. The one-frame model sees only the latest observation, and the two-frame model also sees the difference from the previous observation. Both models use a width-24 spatial Fourier stack with a local encoder, decoder and residual step. AdamW samples one time step per trajectory each epoch. We evaluate autoregressive forecasts up to six steps with 24 and 64 training epochs. Calibration independently fixes the score orientation at each horizon.

For a complex Fourier coefficient, write $\hat z=\hat a e^{i\hat\phi}$ and $z=a e^{i\phi}$. Parseval's identity separates squared field error into sums of
\[
(\hat a-a)^2 + 2\hat a a\{1-\cos(\hat\phi-\phi)\}.
\]
A phase shift can preserve every coefficient magnitude and change the second term. Any score of only these magnitudes is invariant under that intervention. This applies to a specified energy readout and gives a failure mechanism distinct from uncertainty in an active-set threshold.

We replay the two-frame Maxwell-3D model on its held-out fields. Phase contributes $54.1\%$ of squared one-step error, averaging within cases before averaging the three models. At that horizon, the entropy orientation selected for total error gives test $\rho_s=-0.596$ with the phase error and $-0.206$ with the amplitude error. The higher-wavenumber region at radial indices of at least 8 accounts for $36.8\%$ of total error energy. Because phase errors also occur in lower modes, the phase failure is not equivalent to a shortage of high-wavenumber resolution.

\section{What the solver can recover within budget}
\label{app:clock}
We separate three resource constraints. A deadline credits completed solves after inference. A replay with supplied scores charges only the stated operations. A stream limits admissions and work as cases arrive. All gains compare with the uncorrected predictions on that same cohort.

\subsection{Charging the full inference and verification path}
\label{app:live}
We give one Xeon Platinum 8558P CPU worker 100 Darcy coefficients at once. Starting from in-memory coefficients and a loaded seed-zero model, the clock covers log transformation, FNO inference, scoring, sorting, matrix assembly, factorization and solves. We use one thread and warm each policy on calibration. The same ten disjoint test batches run three times with randomized policy order within batch. References enter only after timing. A completed solve replaces the prediction. We record completion times up to 650 ms and credit only solutions available by each earlier deadline. Thus a late solve cannot help an earlier deadline. This measures batch response, excluding model loading, network transport and queueing between clients.

\begin{table}[!htbp]
\centering
\caption{\textbf{Error removed at equal wall time (\%).} Mean of within-batch fractions. Ready denotes median ms through ranking, including prediction. Bold compares the four policies at each cap.}
\label{tab:live}
\small
\begin{tabular*}{.98\linewidth}{@{\extracolsep{\fill}}lrrrrrr@{}}
\toprule
& & \multicolumn{5}{c}{Deadline (ms)}\\
\cmidrule(l){3-7}
Policy & Ready & 240 & 270 & 300 & 330 & 360\\
\midrule
Arrival order & 179 & 27.39 & 41.78 & 56.51 & 70.57 & 85.03\\
Entropy & 182 & 29.38 & 44.10 & 58.90 & 72.77 & 86.50\\
Roughness & 182 & \textbf{32.20} & \textbf{47.28} & \textbf{61.39} & \textbf{74.25} & \textbf{86.61}\\
Cold ILU & 412 & 0 & 0 & 0 & 0 & 0\\
\bottomrule
\end{tabular*}
\end{table}

At 300 ms in Table~\ref{tab:live}, input roughness removes 2.50 pp more error than entropy $[1.18,3.76]$ (2,000 paired draws of the ten batches after averaging repeats). This interval describes these batches on this worker. The cold policy ranks by $\|M^{-1}(1-A\hat u)\|_2/\|\hat u\|_2$ with a fresh incomplete LU per case (drop tolerance $.002$, fill factor 5), retaining the matrix for direct solves. It spends the short budgets on scoring alone. By 500 ms it removes $55.92\%$ of error, when the two cheap policies have already corrected essentially the entire batch.

\subsection{Scoring with and without cached work}
Figure~\ref{fig:clock} uses assembled systems, seed-zero predictions, supplied neural scores and one Xeon Platinum 8558P worker with one BLAS thread. We charge all 512 diagnostics before taking the longest affordable prefix. Actions round up to $.1$ ms. Caps run from 10\% to 100\% of each solver's total cost. The retrospective oracle starts at $V_0=0$ and, for affordable costs $c_i$, sets $V_i(b)=\max\{V_{i-1}(b),V_{i-1}(b-c_i)+g_i\}$ using measured gains $g_i$. Otherwise it keeps $V_{i-1}(b)$. Absolute regret per case is $(V_n(B)-\sum_i g_i^{\mathrm{policy}})/n$, with zero gain on unchecked cases. GPU extraction, assembly and live queue latency are excluded.

At $2.0974$ s, eight steps remove 13.70, 14.75 and 14.83 pp for native, rotated and residual order, versus 16.84 pp for the oracle. The defect ranks gains at $.936$ but costs $7.2185$ s from scratch, exceeding all LU caps. Its four feasible GMRES caps give 36.98--47.77 pp regret, outside the plotted range. With cached factors, scoring costs $.3825$ s and selected corrections remove 13.61 pp. Each correction pays for setup.

We upsample the first 12 geometries by nearest neighbor, scaling the source width and absorbing layer with resolution. From zero starts, median LU times at $128^2,192^2,256^2$ are 63.9, 170.5 and 379.3 ms, versus 118.8, 327.5 and 662.6 ms for ILU plus eight steps. At $256^2$, raising the fill cap from 20 to 40 cuts mean relative error from $62.45\%$ to below $3\times10^{-7}$ at 681.0 ms. These timings describe discrete systems at different accuracies.

\subsection{Chronological verification with variable numerical work}
A stream visits each of 512 distinct test geometries once in four 128-case blocks of rising dielectric contrast. Scores orient on the two low-contrast calibration groups. The fixed policy uses their 80th score percentile. A rolling policy updates the percentile using the last 64 observed scores, including cases kept by the predictor. Threshold updates use only scores available at the current time. We rerun the chronology with 24 seeded assignments of the same test geometries. The variation across assignments reflects ordering and case composition within this finite cohort.

The numerical verifier warm-starts restart-four GMRES, preconditions with the reusable homogeneous inverse, and stops at relative residual $0.025$ or the available cap. We measure the resulting field errors against the direct references and count actual Krylov iterations. Complete runs at the four contrast levels average $2.23$, $9.93$, $28.38$, and $31.71$ iterations under a 32-step cap. Thus the same verification action has different costs and recovery rates across blocks.

For a stream of length $t$, give the work bucket four units per arrival and deduct actual solver work, with a maximum balance of 32 units. The admission-capped rule also receives one credit per arrival, spends five per dispatch, and caps its credit balance at ten. Since both balances remain nonnegative, every prefix can use at most $4t$ Krylov iterations and dispatch at most $\lfloor t/5\rfloor$ fields under the capped rule. The capacity bound holds for any contrast order. Empirical error reduction depends on both which cases are sent and how far their solve converges.

\paragraph{Matching mean spend under drift.}
Instead of matching the iteration allowance, Table~\ref{tab:stream_clock} matches mean cost by mixing adjacent refill rates across episodes. We time 2,048 cases with cached homogeneous preconditioning at four-step restarts through step 32. Each order uses 24 schedules. After 64 initial arrivals, the threshold is the previous 64 scores' 80th percentile. Random requests have probability $.2$. Each arrival earns $.2$ calls (capacity two) and $.25,.5,1,2,4$ or $8$ ms (capacity 32 ms). We charge residuals and interrupted work, keeping the last completed restart. We interpolate the mean gain and the admitted counts between the adjacent measured costs that bracket each target. This matches average spend, without imposing a per-case deadline. Small gaps lack independent replication.

\begin{table}[!htbp]
\centering
\caption{\textbf{Equal mean CPU spend.} Reduction in sequence mean error (\%) at each ms per arrival. Bold marks the largest observed gain.}
\label{tab:stream_clock}
\small
\begin{tabular*}{.92\linewidth}{@{\extracolsep{\fill}}lrrrrrrrr@{}}
\toprule
& \multicolumn{4}{c}{Increasing contrast} & \multicolumn{4}{c}{Mixed order}\\
\cmidrule(lr){2-5}\cmidrule(l){6-9}
Policy & 0.5 & 1.0 & 1.5 & 2.0 & 0.5 & 1.0 & 1.5 & 2.0\\
\midrule
Random & 1.40 & 2.82 & 3.78 & 4.27 & \textbf{1.20} & \textbf{2.78} & \textbf{3.64} & \textbf{4.27}\\
Entropy & \textbf{1.55} & 3.17 & 4.22 & 4.71 & 1.17 & 2.74 & 3.62 & 4.22\\
Residual & 1.34 & \textbf{3.23} & \textbf{4.54} & \textbf{5.41} & 0.10 & 0.46 & 0.80 & 1.13\\
\bottomrule
\end{tabular*}
\end{table}

\begin{figure}[!htbp]
\centering
\includegraphics[width=.96\linewidth]{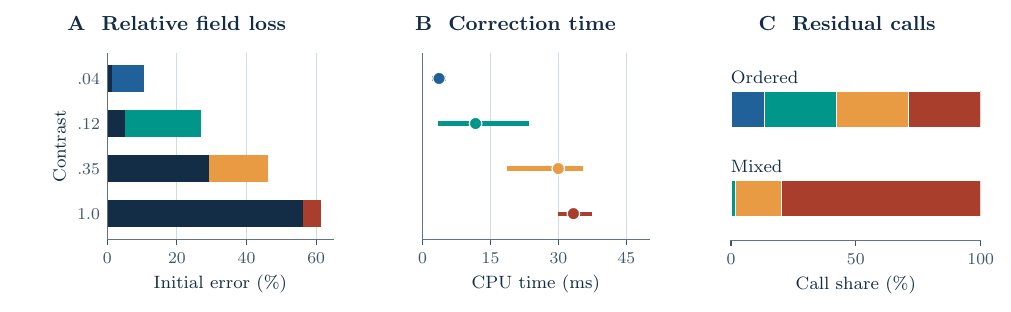}
\caption{\textbf{Why a large residual can be a poor investment.} For each contrast, the first panel shows the initial loss and the part remaining after up to 32 Krylov steps. The second shows elapsed time with the 10th and 90th percentiles. The last shows the share of admitted residual requests by contrast at a mean spend of 2 ms per arrival.}
\label{fig:admission}
\end{figure}

\paragraph{Which calls consume the budget?}
At 2 ms per arrival in Figure~\ref{fig:admission}, the mixed residual policy spends 56.54 of 70.96 admitted calls on the highest contrast, compared with 22.58 of 77.75 for increasing contrast. The hardest band costs 33.29 ms on average for the full correction and reduces mean relative error by only .051. At the second contrast level, 11.70 ms recovers .221. The residual is sensitive to the size of the initial discrepancy but ignores how much can be corrected within a restart budget.

\paragraph{Separating order from case composition.}
In the original schedules each geometry occurs once. Mixing preserves the four counts but can change which contrast is assigned to a geometry. In a second replay we keep all 512 geometry--contrast pairs from each increasing schedule. We interleave the four groups in the mixed order, preserving their internal order. At the same mean spend of 2 ms, residual screening removes 1.34\% of error and random requests remove 4.11\%. The reversal survives this restriction. Both replays reuse measured trajectories on one machine.

\subsection{From a host batch to a returned solution}
\label{app:deadline}
The vorticity timing in Table~\ref{tab:deadlines} uses an A100-SXM4-80GB with PyTorch 2.7.1. We warm each method three times, start with 100 host inputs and synchronize after prediction, scoring with top-20 selection and numerical correction. Timing ends with the returned host fields. A full solve integrates all inputs directly. Both pathways use the same double-precision RK4 integrator and return single-precision fields. The random comparator uses prepared random keys. Input ranking uses the initial Laplacian norm. External queueing is excluded. The deadline assigns zero gain to late batches. This is a within-batch decision, whereas Table~\ref{tab:flow_scores} ranks all 2,000 cases together.

\begin{table}[!htbp]\centering\caption{Twenty disjoint batches appear under five frozen predictors, giving 100 timings per policy and grid. We randomize execution order after warmup. Gains pool loss over all runs. Late batches earn zero credit. Full solves return single-precision fields, so values rounding to 100\% have a small residual error.}\label{tab:deadlines}\resulttableformat
\begin{tabular*}{\linewidth}{@{\extracolsep{\fill}}llrr rrrr@{}}
\toprule
&&\multicolumn{2}{c}{Latency (ms)}&\multicolumn{4}{c}{Field loss removed (\%) by deadline}\\
\cmidrule(lr){3-4}\cmidrule(lr){5-8}
Grid & Policy & Median & 95th & 40 ms & 60 ms & 80 ms & 100 ms\\\midrule
$32^2$ & Random &30.24&30.96&19.97&19.97&19.97&19.97\\
& Input &30.32&30.96&19.67&19.88&19.88&19.88\\
& Spread &36.79&39.35&23.17&24.13&24.13&24.13\\
& Defect &31.30&32.71&25.37&25.65&25.65&25.65\\
& Solve all &\textbf{28.20}&\textbf{29.48}&\textbf{100.00}&\textbf{100.00}&\textbf{100.00}&\textbf{100.00}\\\midrule
$64^2$ & Random &61.91&63.31&0&0&19.92&19.92\\
& Input &61.97&62.73&0&0&19.98&19.98\\
& Spread &82.23&83.32&0&0&0&26.04\\
& Defect &62.93&63.96&0&0&25.87&25.87\\
& Solve all &\textbf{56.62}&\textbf{57.55}&0&\textbf{99.05}&\textbf{100.00}&\textbf{100.00}\\\bottomrule
\end{tabular*}\end{table}

\paragraph{Batch size and numerical precision.}
We repeated the $64^2$ timing on a second, shared GPU (compute capability 12.0). The same 2,000 fields and five fits give 660 matched batches across sizes 20, 100, 250 and 500. We shuffle batches and policy order and check every returned field. For 32 Runge--Kutta steps in double precision, the median paired time difference (defect minus solving all, in ms) is $+4.48,-43.32,-106.16,-240.93$ in order of size. Repeating both policies in single precision gives $+4.04,+4.60,+8.66,+5.33$ ms. The largest relative discrepancy of the single-precision full solve from the double-precision reference is $1.70\times10^{-7}$ or less. The smaller solve batch saves time only when this saving covers inference and scoring.

\paragraph{Repeating the fits on a second GPU.}
We repeated the training recipe and regenerated the evaluation fields from the original seeds. At step eight on $64^2$, the defect minus spread differences were $+1.15$, $-1.20$ and $-2.48$ pp for vorticity, kinetic energy and enstrophy. All three signs recurred on $32^2$. On $64^3$ phase fields, projecting dense uncertainty onto free energy increased recovery from $14.92\%$ to $23.87\%$. The diagonal projection reduced it from $21.81\%$ to $14.47\%$. All ten intervals exclude zero after a Bonferroni adjustment over three flow and two phase contrasts on each grid. We use 20,000 paired case resamples, reranking within each draw and holding the fits fixed. This tests numerical reproducibility on the same design.

\paragraph{Two calibration questions.}
We set a severity threshold at the 90th percentile of error on the first 500 calibration cases. For the other 500, let $n$ be the number of severe cases. We choose the largest positive $k$ with $\Pr\{\mathrm{Bin}(n,.10)<k\}\le .05$ and bypass the solver for scores below the $k$th smallest severe score. If none qualifies, every case is checked. The binomial tolerance limit is per fixed model under independent sampling. Separately, we fit a log-linear error scale to the first 500 and multiply by the 476th smallest error-to-scale ratio on the next 500. Empirical marginal coverage of these nominal 95\% split conformal upper bounds ranges from 93.42\% to 96.39\% across the eight grid, horizon and score combinations.

\begin{table}[!htbp]\centering\caption{Macro averages over five models. The two denominators are all test cases and severe test cases. The rule targets a population miss rate under independent, identically distributed sampling. A single model can exceed 10\% empirically, as one $64^2$ step-one ensemble did (25 of 234). This experiment allows variable workloads.}\label{tab:risk_new}\resulttableformat
\begin{tabular*}{.90\linewidth}{@{\extracolsep{\fill}}ll rr rr@{}}
\toprule
&&\multicolumn{2}{c}{Bypass rate (\%)}&\multicolumn{2}{c}{Severe cases missed (\%)}\\
\cmidrule(lr){3-4}\cmidrule(lr){5-6}
Grid&Step&Defect&Spread&Defect&Spread\\\midrule
$32^2$&1&\textbf{86.41}&52.94&\textbf{5.86}&6.98\\
&8&\textbf{79.25}&50.07&5.24&\textbf{4.98}\\
$64^2$&1&\textbf{77.75}&72.58&8.06&\textbf{4.86}\\
&8&\textbf{57.77}&24.22&4.17&\textbf{3.91}\\\bottomrule
\end{tabular*}\end{table}

\subsection{Recoverable loss on independent arrivals}
\label{app:fresh_stream}
Recomputing all 2,048 legacy residuals gives maximum discrepancy $1.89\times10^{-7}$ and zero changed requests. Every score was affordable. In the new replay, only paid observations enter the rolling window. Each independent batch contains 128 fresh geometries per contrast. Three batches fit a ridge model (penalty 10) on contrast indicators, standardized observables and their squares. It estimates initial loss, cumulative improvement and time at eight restart horizons from 4 to 32 iterations. One calibration batch sets an 80th-percentile admission threshold for each fitted policy. The horizon maximizes the predicted gain or gain per unit time before admission. We freeze the predictor and policies, then permute the same fields 24 times within each of twelve independent test batches. Mean spend interpolates between measured refill settings without extrapolation. Incomplete restarts consume time and return the last completed iterate.

The planned gain-per-time comparison is undefined at 2 ms. At 0.5 ms it trails a simple contrast-group policy. At 2 ms the gain-only policy exceeds random requests by 5.05 pp $[4.75,5.35]$, while the rolling residual trails by 2.95 pp $[2.83,3.05]$. These secondary percentile intervals use 4,000 paired resamples of whole test batches. Repeating the 24 order and policy draws per batch with new seeds and unchanged costs gives $1.34\%$, $4.30\%$ and $9.34\%$ for rolling residuals, random requests and predicted gain on mixed streams.

\paragraph{Choosing the spend before seeing a batch.}
For each mixed batch, we choose a mixture of adjacent refill rates from costs on the other eleven batches, targeting 2 ms per arrival. We then evaluate the mixture in expectation on the held-out batch. Predicted gain removes more loss than random requests on all twelve, averaging $9.38\%$ versus $4.32\%$ at 2.004 and 2.000 ms. Its individual batch means span 1.67--2.24 ms. The target controls average expenditure and gives no per-batch guarantee. The gain-per-time rule cannot reach 2 ms in any fold.

\paragraph{A measured slow-solver control.}
We initialize three-dimensional variable-coefficient diffusion with a homogeneous inverse and one residual update. Preconditioned conjugate gradients target a relative residual of $10^{-9}$. On grids of $48^3$, $64^3$ and $96^3$ we time 256, 128 and 64 cases. Median solve costs are 222, 578 and 5,655 ms. Median ratios to incremental residual scoring are 148, 149 and 447. At the largest grid mean initial error is $3.33\%$. With 20\% of total reference time, scoring by conductivity standard deviation, residual and preconditioned defect removes $35.97\%$, $32.65\%$ and $30.09\%$ respectively. These CPU measurements use a numerical initial approximation.

\subsection{How the price of a solve changes the comparison}
Suppose inference is already paid for and $n=1,000$ fields share a remaining budget equal to 200 uniform exact solves. If one solve costs $r$ times the incremental cost of scoring a field, the policy can pay for $\max(0,\lfloor 200-1000/r\rfloor)$ corrections. At $r=5$, scoring alone exhausts the budget. At $r=100$ it costs ten calls, and at $r=10^4$ it costs less than one. The last fractional call is unavailable under a strict budget. We keep the original rankings fixed and charge this hypothetical price to each score in turn.

\begin{figure}[!htbp]
\centering
\includegraphics[width=.56\linewidth]{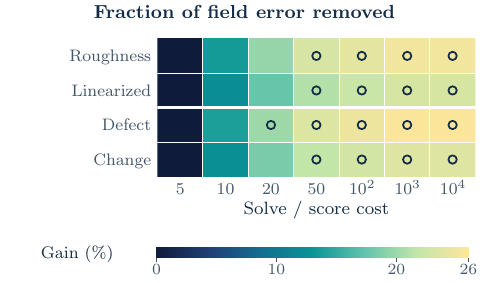}
\caption{\textbf{Sensitivity to an assumed cost ratio.} Color gives the fraction of field error removed (0--26\%). Circles identify gains above the expected 20\% of a random policy with free scores. The first two rows use Darcy pressure and the last two use one-step vorticity.}
\label{fig:prices}
\end{figure}

At $r=20$, the 150 highest-ranked fields capture 19.63\% of pressure loss by roughness and 17.67\% by dense linearized variance in the 32-direction subspace. At $r=100$, the corresponding fractions rise to 24.10\% and 22.16\%. The vorticity defect captures 20.03\% and 24.70\% at the same two ratios. Once scoring displaces few solves, differences in which cases receive the available calls dominate. This calculation varies only the relative price. It provides no timing estimate for a larger grid or a three-dimensional solver.

\section{Controls for the score comparisons}
\label{app:cohort_map}

\subsection{Which uncertainty estimates change the queue?}
\label{app:native}
We train two predictors per seed in 14 settings, a Fourier model with three posterior scores and a spectral-normalized neural Gaussian process (SNGP). The primary comparison uses the same cases and three seeds (84 fits). We minimize squared field loss with AdamW for 16 epochs at learning rate .006 and select by validation loss.

\begin{table}[!htbp]
\centering
\caption{\textbf{Uncertainty and verification across physical tasks.} All values after the sample counts are percentages. $E$ is mean relative field error. Scores report the fraction of original field loss removed by replacing the highest-scored fifth. Bold marks the largest displayed gain per fixed predictor. $D$ is the fraction of decisions that differ between LUNO and KFAC. SNGP has its own errors and ranks its own predictions.}
\label{tab:native_matrix}
\resulttableformat
\setlength{\tabcolsep}{2pt}
\begin{tabular*}{\linewidth}{@{\extracolsep{\fill}}llrrrrrrr@{}}
\toprule
&&\multicolumn{5}{c}{Common predictions}&\multicolumn{2}{c}{SNGP}\\
\cmidrule(lr){3-7}\cmidrule(lr){8-9}
Task & Train/val/test & $E$ & LUNO & Diag. & KFAC & $D$ & $E$ & Gain\\\midrule
Darcy & 1024/256/500 & 14.41 & \textbf{19.97} & 19.75 & 19.46 & 31.20 & 13.15 & 19.63\\
Darcy + FNO & 1024/256/500 & 0.881 & 22.01 & 22.00 & \textbf{22.31} & 10.80 & 0.879 & 22.21\\
Vorticity & 1024/256/500 & 11.64 & 23.17 & \textbf{23.34} & 22.75 & 13.07 & 11.64 & 22.14\\
Vorticity + FNO & 1024/256/500 & 0.711 & 20.78 & 20.95 & \textbf{23.59} & 26.80 & 0.711 & 22.20\\
Vorticity + midpoint & 512/128/300 & 0.362 & 22.89 & 22.44 & \textbf{28.99} & 24.44 & 0.362 & 29.26\\
\midrule
Phase field & 384/96/200 & 6.57 & 19.65 & \textbf{19.74} & 19.68 & 9.33 & 6.52 & 19.67\\
Phase field + split & 120/40/100 & 0.033 & 19.72 & 19.81 & \textbf{20.09} & 25.33 & 0.034 & 19.96\\
Diffusion + update & 144/48/100 & 1.72 & \textbf{44.32} & 44.24 & 42.95 & 7.33 & 1.90 & 42.73\\
\midrule
Dielectric pulse & 512/256/500 & 3.03 & 20.00 & 19.78 & \textbf{26.23} & 28.00 & 5.92 & 22.41\\
Staircase & 240/120/120 & 0.161 & 22.57 & \textbf{22.70} & 21.55 & 15.56 & 0.930 & 26.36\\
\midrule
Advection & 1600/400/800 & 70.66 & \textbf{17.97} & 17.94 & 16.69 & 29.67 & 70.57 & 15.96\\
Maxwell & 300/75/75 & 89.18 & 19.45 & 19.44 & \textbf{19.74} & 11.56 & 90.15 & 19.77\\
Steady EM & 800/200/500 & 95.16 & \textbf{20.06} & \textbf{20.06} & 20.04 & 10.93 & 96.58 & 20.02\\
Full contrast & 800/200/500 & 88.58 & 19.45 & 19.37 & \textbf{19.66} & 11.87 & 88.58 & 20.00\\
\bottomrule
\end{tabular*}
\end{table}

\paragraph{What is shared.}
A pointwise lift maps standardized inputs and coordinates to 12 GELU channels. A scalar Fourier branch mixes a learned projection of these channels. The prediction combines the branch output with the lift using an affine readout. We use the authors' LUNO implementation~\citep{magnani2025luno} for the Fourier block and its last-block Gaussian process. We vary the real and imaginary spectral weights, local weight and bias, keeping the other weights fixed. The retained mode shapes are $(9)$, $(3,2)$ and $(3,3,2)$ in one, two and three dimensions. The dense precision sums spatially averaged Jacobian Grams over training fields. The diagonal control removes off-diagonal entries before inversion. The score averages marginal variances. We check that the Gaussian-process mean agrees with the predictor and that direct Jacobian contraction recovers the propagated variance.

KFAC~\citep{martens2015optimizing} uses a different parameter block on the very same predictions. For the final affine map we use the Kronecker product of the augmented feature Gram and the training residual Gram, damping each factor separately. Thus this comparison changes both the block and the approximation. SNGP~\citep{liu2020simple} constrains the lift, mixing and spectral branch norms, trains through 32 random Fourier features, and estimates precision from their training Gram. Each precision or factor adds $.001$ times its mean diagonal, with a floor of $10^{-8}$. We rank large variance first throughout. Tables~\ref{tab:native_matrix} and~\ref{tab:transfer_dispatch} use the dense block from KFAC-JAX and the Edward2 Gaussian-process layer with our spectral constraints. Against our separate implementation, KFAC changes 0 of 15,585 test decisions. Across 42 matched retrainings, the largest absolute change in SNGP field gain is 0.077 pp.

\paragraph{Sensitivity to training and multiple comparisons.}
We reserved a fourth fit of each configuration for a separate check on the same split. KFAC minus LUNO agreed in sign with the three-fit mean in 12 of 14 settings. The exceptions were uncorrected Darcy and full-contrast EM. In the four-fit means, five gaps exclude zero after adjusting across 14 configurations. They favor KFAC on the two FNO corrections, midpoint vorticity, the dielectric pulse and split-step phase fields. For midpoint vorticity the gap is $5.78$ pp $[3.90,7.62]$. We use 20,000 paired field resamples with Bonferroni-adjusted percentile limits for a nominal family level of $95\%$. These intervals condition on the fits. With a fifth fit per setting, 6 of the 14 adjusted intervals exclude zero. The Maxwell lower limit is only $0.001$ pp. The five-fit midpoint vorticity gap is $6.08$ pp $[4.12,8.05]$.

\paragraph{How to read the task differences.}
The $32^2$ FNO rows use a frozen predictor as a starting field for the learned correction. The $64^2$ midpoint row takes a single explicit midpoint step. The $64^3$ split row starts with one Strang step and $48^3$ diffusion starts with one preconditioned update. These differ from the predictors in Sections~\ref{sec:verification_value} and~\ref{sec:physics}. For the staircase we subsample the spatial grid to $128\times64$ and use separate sets of eight, four and four frequencies. Maxwell predicts the third frame of each $32^3$ sequence from the first two. The last four rows have large prediction errors and serve as failure controls. A large fraction of loss removed need not imply a small error after correction.

\paragraph{Paired comparisons.}
KFAC minus LUNO is $-1.37$ pp $[-3.29,1.28]$ on diffusion. On $32^2$ vorticity the difference changes from $-.42$ pp $[-.74,-.12]$ to $+2.81$ pp $[2.20,3.45]$ when the correction starts at an FNO prediction. The intervals resample fields 4,000 times with common indices, fixed models and a fresh cutoff on each draw. These are exploratory pointwise intervals.

\subsection{Does the same queue recover the physical observable?}
\label{app:dispatch}
We freeze the common predictors on Darcy + FNO, pulse, vorticity + midpoint and phase field + split. For each fit the supplement accepts a vector of scores in test order. It sends the largest scores first, resolving ties by case index, and reports gains from Eq.~\eqref{eq:gain} and paired differences against a user-selected baseline. SNGP supplies only a ranking. Ensemble variance uses the three common models. We train three additional models per task with 10\% channel dropout before the readout and sample 20 masks per case. Both variances average over sites.

Output roughness is the root sum of mean squared forward differences along the spatial axes. On Darcy we use the discrete pressure residual and east discharge. On the pulse we compare with a 12-step centered solution and measure mean squared amplitude in the rightmost 16 interior columns. On $64^2$ vorticity we use the preconditioned trapezoidal defect. On the $64^3$ phase field we compare with two Strang steps. Both coarse solutions enter as relative field discrepancies. These scores have different evaluation costs.

The defect minus KFAC gaps on Darcy are $1.70$ pp $[.44,3.04]$ for pressure and $4.57$ pp $[1.10,7.84]$ for discharge. The corresponding vorticity gaps are $1.51$ pp $[1.01,2.11]$ for the field and $-.65$ pp $[-1.57,-.06]$ for kinetic energy. These intervals are pointwise. Applying the same 20,000-draw procedure to the eight comparisons in Table~\ref{tab:transfer_dispatch}, only the field gains on the pulse, vorticity and phase fields exclude zero. With 32 validation labels, choosing for free energy instead of field loss raises mean test recovery of free-energy loss from $19.74\%$ to $21.35\%$ over 20 shared subsets. For vorticity, switching to kinetic energy lowers its recovery from $21.49\%$ to $21.37\%$.

\subsection{Serving a request through numerical correction}
\label{app:serving}
An independent test client generates 50 batches of 20 new Darcy inputs. A CPU service receives a batch over a private HTTP socket, computes the initial FNO and the trained correction, scores the fields, solves four full problems, and returns the predictions, scores and corrected fields. The client solves all 1,000 cases independently. Every selected result agrees with its reference within $10^{-6}$ in maximum absolute error, and every unchecked field is unchanged. We randomize method order within each batch after two warmups. The client clock includes serialization, transport, computation and return.

\begin{table}[!htbp]\centering
\caption{\textbf{Serving 1,000 new Darcy cases.} We use seed zero of the Darcy correction with our service implementation. Latencies are milliseconds per request. Gains are percentages of initial pressure and discharge loss removed. SNGP changes the predictor.}
\label{tab:request_times}
\resulttableformat
\begin{tabular*}{.96\linewidth}{@{\extracolsep{\fill}}lrrrrrr@{}}
\toprule
Method & Requests & Median & P95 & P99 & Pressure gain & Discharge gain\\\midrule
LUNO&50&51.51&73.09&79.93&22.06&18.89\\
KFAC&50&\textbf{48.30}&\textbf{69.27}&\textbf{71.44}&\textbf{22.21}&19.34\\
SNGP&50&54.16&74.35&75.63&22.05&\textbf{21.19}\\\bottomrule
\end{tabular*}\end{table}

On the requests in Table~\ref{tab:request_times}, LUNO and KFAC disagree on 118 of 1,000 decisions. Resampling whole request batches 4,000 times gives a KFAC minus LUNO interval of $[-.62,.85]$ pp for pressure gain and $[-1.23,2.27]$ pp for discharge gain. In a separate load test, 120 further requests yield identical responses at one, four and eight concurrent clients. The 95th percentile grows from 65.52 to 229.04 and 487.95 ms, respectively. A second service run reproduced every selected index and both losses for all 150 measured requests. Responses again agreed across all three concurrency levels.

\paragraph{Vorticity requests on an accelerator.}
The second service (Table~\ref{tab:http_vort}) uses four-block FNOs on an A100. KFAC scores the existing predictors. For SNGP we train a separate residual predictor with spectral normalization of the pointwise convolutions and 64 random Fourier features. Training uses 4,096 fields, 32 epochs of AdamW with cosine decay from .003 and selection on 512 validation fields. For each seed and grid a loopback HTTP client sends the same 100 timed batches of 20 after two warmups. The server integrates four selected inputs and returns all forecasts and corrections. Across 1,200 timed requests, all checked fields agree with the reference to relative error below $10^{-5}$ and the remaining forecasts are unchanged.

\begin{table}[!htbp]\centering
\caption{\textbf{From request to corrected vorticity.} Means over three seeds of per-model latency quantiles (ms), initial relative field error (\%) and losses removed (\%). Bold compares systems within each grid. The two methods use different forecasts.}
\label{tab:http_vort}
\resulttableformat
\begin{tabular*}{\linewidth}{@{\extracolsep{\fill}}llrrrrrrr@{}}
\toprule
Grid&System&Median&P95&P99&Error&Field gain&Energy gain&Enstrophy gain\\\midrule
$32^2$&KFAC&\textbf{29.26}&\textbf{29.94}&\textbf{32.16}&.720&23.86&\textbf{23.60}&\textbf{23.73}\\
&SNGP&29.87&31.98&36.69&\textbf{.636}&\textbf{24.63}&22.52&22.50\\\midrule
$64^2$&KFAC&\textbf{59.08}&\textbf{60.50}&\textbf{62.18}&.425&24.99&\textbf{22.94}&\textbf{23.38}\\
&SNGP&60.88&62.72&65.05&\textbf{.375}&\textbf{27.48}&22.36&23.33\\\bottomrule
\end{tabular*}\end{table}

\clearpage
\subsection{Frozen predictions and alternative readouts}
\label{app:score_readouts}
The masked wavelet neural operator (MWNO) uses threshold gates in the forward pass. A change to the scoring coordinates leaves these gates fixed. Dense WNO, FNO and Fourier-DeepONet use thresholds only for scoring. The LaMO control measures dispersion in state-space updates~\citep{tiwari2025latent}. A feature near its threshold can occur on either side of the error distribution, so we set score orientation on calibration cases.
On EM (10,000/1,000/1,000 fields), five matched MWNOs reach $\rho_s=.459$ and five dropout-trained models evaluated deterministically reach $.507$ with Haar scoring. The matched models also screen 1,000 fresh fields. On five compact Haar predictors trained on 2,000 fields each, we rotate adjacent scoring sites by $\pm15^\circ,\pm30^\circ,\pm45^\circ$ along either axis. Each transform preserves predictions and detail energy (relative discrepancy at most $6.7\times10^{-8}$). After orienting scores on calibration, we maximize decision changes within .03 of native mean Spearman and .004 of native retained ratio. The selected horizontal $+30^\circ$ gives test intervals $[-.089,.006]$ and $[-.0004,.0026]$ for these differences.

At each site we pool three detail bands across $C$ channels. The predictor keeps its original gates during intervention.
\begin{align}
 E_j&=C^{-1}\sum_c\|(v^{\rm LH}_{jc},v^{\rm HL}_{jc},v^{\rm HH}_{jc})\|_2,\qquad \tau_j=\operatorname{Quantile}_{.85}(E_j),\label{eq:energy}\\
 g_j&=\sigma((E_j-\tau_j)/.2),\label{eq:soft_gate}\\
 H_L&=\operatorname{mean}_{\text{all sites, levels and blocks}}h(g_j).\label{eq:entropy}
\end{align}
\begin{algorithm}[H]
\microtypesetup{protrusion=false}
\caption{Single-pass MWNO prediction and allocation-entropy readout.\protect\newline
\textbf{Note:} The input is a coefficient field \texttt{a}. Energy, gates, and pooling follow Eqs.~\eqref{eq:energy}, \eqref{eq:soft_gate}, and \eqref{eq:entropy}.}
\label{alg:singlepass}
\begin{lstlisting}[style=paper-pseudocode]
v = lift(a, theta)
S = []
for block in range(1, B + 1):
LL, detail = dwt(v)
for j in (1, 2):
energy = detail_energy(detail[j])
gate = sigmoid((energy - quantile(energy, .85)) / .2)
S.extend(binary_entropy(gate).flatten())
detail[j] = gate * detail[j]
end for
v = v + idwt(mix(LL, detail, theta[block]))
end for
return project(v, theta), mean(S)
\end{lstlisting}
\end{algorithm}

The bottom entropy quintile contains 70, 74, 70, 67 and 66 of the worst 200 independent EM cases before sign calibration and 11, 9, 13, 11 and 13 afterward (random expectation 40).

\end{document}